\pdfoutput=1
\documentclass[11pt]{article}

\usepackage[letterpaper,margin=1in]{geometry}
\usepackage[T1]{fontenc}
\usepackage{lmodern}
\usepackage{microtype}
\usepackage{graphicx}
\usepackage{booktabs}
\usepackage{array}
\usepackage{caption}
\usepackage{amsmath}
\usepackage{amssymb}
\usepackage{mathtools}
\usepackage{amsthm}
\usepackage{xcolor}
\usepackage{colortbl}
\usepackage[numbers,sort&compress]{natbib}
\usepackage{algorithm}
\usepackage{algorithmic}
\usepackage[hyperfootnotes=false]{hyperref}

\hypersetup{
  hidelinks,
  pdftitle={Off-Support Geometry of Few-Step Diffusion and Flow Matching},
  pdfauthor={Ziqi Zhao, Chuanzheng Shi, Yu Chen, Qingjian Ni},
  pdfsubject={Preprint},
  pdfkeywords={Diffusion Models, Gaussian Flow Matching, Few-Step Sampling, Large Deviations, Stein Identity, Manifold Geometry}
}

\definecolor{oursrow}{HTML}{EDF4FD}
\definecolor{oursnavy}{HTML}{1D5BB8}
\newcommand{\variant}{\hspace*{0.75em}}
\newcommand{\steinrow}[1]{\variant\textcolor{oursnavy}{\textbf{+ Self-Stein}} (Ours, $K_{\mathrm{mc}}{=}#1$)}
\newcommand{\steinnoext}[1]{\variant\textcolor{oursnavy}{\textbf{+ Self-Stein}} (no extra, $K_{\mathrm{mc}}{=}#1$)}
\DeclareMathSizes{7.6}{8}{5}{5}
\DeclareMathSizes{7.8}{8}{5}{5}
\DeclareMathSizes{8.5}{8}{6}{5}

\theoremstyle{plain}
\newtheorem{theorem}{Theorem}
\newtheorem{proposition}{Proposition}

\newtheorem{corollary}{Corollary}
\theoremstyle{definition}

\theoremstyle{remark}

\newcommand{\R}{\mathbb{R}}
\newcommand{\E}{\mathbb{E}}
\newcommand{\dd}{\mathrm{d}}
\newcommand{\eps}{\varepsilon}
\newcommand{\KL}{\mathrm{KL}}
\newcommand{\diam}{\operatorname{diam}}
\newcommand{\conv}{\operatorname{conv}}
\newcommand{\supp}{\operatorname{supp}}
\newcommand{\relint}{\operatorname{relint}}
\newcommand{\tr}{\operatorname{tr}}
\newcommand{\cov}{\operatorname{Cov}}
\newcommand{\pmval}[2]{#1\,${\pm}$\,#2}

\title{Off-Support Geometry of Few-Step Diffusion and Flow Matching}
\author{%
  Ziqi Zhao\quad Chuanzheng Shi\quad Yu Chen\quad Qingjian Ni\thanks{Corresponding author: \texttt{nqj@seu.edu.cn}.}\\[0.5em]
  \normalsize School of Computer Science and Engineering, Southeast University, Nanjing, China\\[0.25em]
  \small\texttt{\{ziqizhao, shichuanzheng, chenyu02, nqj\}@seu.edu.cn}
}
\date{}

\begin{document}

\maketitle

\begin{abstract}
Score-based diffusion and Gaussian flow matching achieve strong fidelity, yet few-step generation produces off-support geometric artifacts.
Even with exact vector fields and small terminal noise, samples bridge modes, web junctions, and plug cavities.
Unifying diffusion denoising and flow-matching Euler steps, we show posterior covariance governs off-support distortion and black-box detection.
Empty-ball large deviations reveal exponential cavity amplification under posterior splitting, while multi-step Euler analysis on symmetric modes proves a quadratic step-count barrier in the gap-to-noise ratio.
We separate smooth, branching, and disconnected regimes and prove a density-ratio identity for arbitrary measures telescoping across positive steps.
Through Stein's identity, this covariance yields an exact population upper bound on squared support distance and a sample-centered, derivative-free estimator from black-box queries.
It stays invariant to ambient dimension and curvature through third order while avoiding the blind spots of displacement-only scores in symmetric cavities.
Analytic checks verify our theory, and experiments across curve networks, perforated solids, and robotics confirm matched-budget or low-latency artifact suppression while preserving structure and diversity.
\end{abstract}

\section{Introduction}
\label{sec:intro}

\begin{figure}[htbp]
  \centering
  \includegraphics[width=\textwidth,trim=0 2bp 0 2bp,clip]{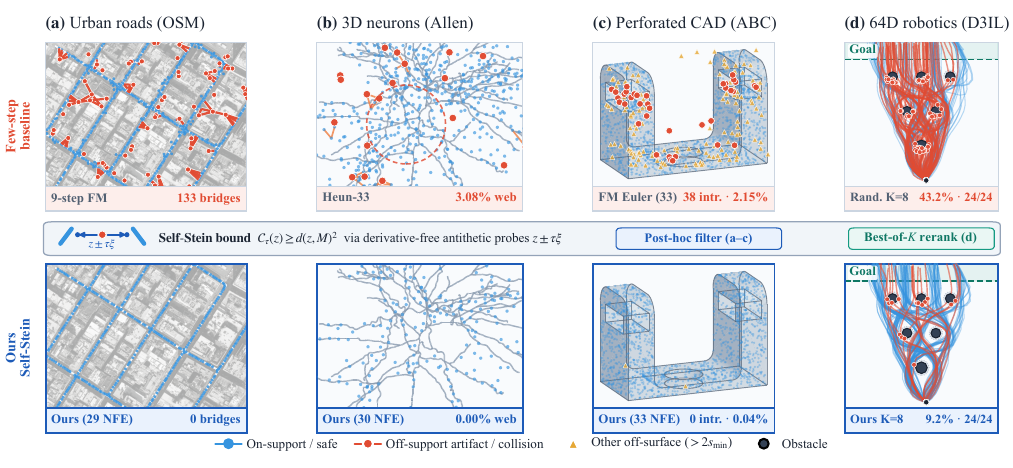}
  \caption{\textbf{Off-support artifacts and removal via Self-Stein.} Top: few-step sampling causes Manhattan bridges (a, 9-step FM), neuronal webbing (b), CAD hole intrusions (c), and 64D robot collisions (d). Bottom: Self-Stein filters point clouds (a--c) and reranks eight four-step candidates on one seed (d), clearing intrusions while preserving structure and diversity. Matched-budget results appear in Tables~\ref{tab:e2-real}--\ref{tab:e4-d3il}.}
  \label{fig:hero}
\end{figure}

Score-based diffusion and Gaussian flow matching (FM) transport Gaussian noise along score or velocity fields to sample complex distributions \citep{ho2020ddpm,song2021sde,karras2022edm,lipman2023flow,liu2023rectified,albergo2023interpolants}.
In scientific and engineering domains, however, data supports are rarely convex.
Street grids, neuronal arbors, perforated parts, and multimodal robot trajectories feature holes, narrow gaps, thin walls, and branching junctions.
Under few-step sampling, points spill into these voids, bridging city blocks, webbing forks, plugging holes, and hitting obstacles (Figure~\ref{fig:hero}).

These artifacts persist even when the vector field is exact and terminal noise is small.
\emph{With an exact field, where do finite-step denoising updates place off-support mass, and how can we detect such artifacts without retraining or differentiating through the network?}
This question matters in geometric reconstruction, where cavities fill despite low average error, and in real-time robotics, where averaging avoidance paths causes obstacle collisions \citep{chi2023diffusion,jia2024d3il}.
Convergence bounds control global distances or divergences rather than local support violations \citep{debortoli2022convergence,chen2023sampling,chen2026highaccuracy}, while prior work on hallucinations targets mode interpolation or trajectory variance \citep{aithal2024understanding}.
Simple heuristics fall short.
Shrinking terminal noise leaves early-step intrusions intact (Figure~\ref{fig:theory}a), whereas distortion scales from quadratic curvature bias to linear junction webbing and two-step cavity mass (Figure~\ref{fig:theory}b).
Density filters erode thin structures and rare modes, exact divergence traces require backpropagation and poorly separate cavities, and displacement-only scores collapse in multi-axis cavities.

A single geometric quantity, the clean-data posterior covariance, governs both off-support distortion and derivative-free detection.
Near competing support points, the posterior splits across voids, pulling conditional-mean steps off support while inflating variance.
Unifying diffusion denoising with flow-matching Euler updates, we trace this splitting through empty-ball large deviations, three geometric regimes, and a density-ratio identity for arbitrary measures.
Stein's identity turns this exact population distance bound into a sample-centered, derivative-free estimator (Self-Stein) evaluated from forward queries alone.
We bound its pointwise estimation error under learned denoisers and prove third-order invariance to ambient dimension and curvature, enabling threshold transfer across dimensions without retuning.

\noindent\textbf{Contributions.}\nopagebreak
\begin{itemize}
\setlength{\topsep}{2pt}\setlength{\partopsep}{0pt}\setlength{\itemsep}{1pt}\setlength{\parsep}{0pt}
\item \textbf{Few-step failure theory (Sections~\ref{sec:setup}--\ref{sec:geometry}).} We unify diffusion denoising and flow-matching Euler steps. Within this framework, we prove empty-ball large \mbox{deviations}, cavity amplification, and a symmetric-mode Euler step-count barrier (Theorem~\ref{thm:ldp}, Proposition~\ref{prop:twopoint}), and separate three geometric regimes (Theorem~\ref{thm:regimes}).
\item \textbf{Density control and Self-Stein distance bound (Section~\ref{sec:stein}).} We prove a density-ratio identity for arbitrary measures (Theorem~\ref{thm:density}) and a derivative-free support-distance bound with finite-probe error control (Theorem~\ref{thm:stein}). Self-Stein adds invariance to ambient dimension and curvature (Corollary~\ref{cor:self-stein}, Algorithm~\ref{alg:stein}) and avoids cavity blind spots (Proposition~\ref{prop:stein-nec}).
\item \textbf{Cross-domain verification (Section~\ref{sec:exp}).} We verify core theoretical predictions analytically. Across urban grids, 3D neurons under transferred thresholds, perforated 3D solids, and robotics, Self-Stein suppresses artifacts within matched sampling or reranking budgets while preserving structure and diversity.
\end{itemize}

\section{Unified Denoising and Flow-Matching Steps}
\label{sec:setup}

To unify diffusion \citep{karras2022edm} and Gaussian flow matching, let clean data $X \sim \mu$ have compact support $M := \supp\mu \subset \R^D$ unless stated otherwise.
Let $Z \sim \mathcal{N}(0, I_D)$ be standard Gaussian noise independent of the data, and let $\phi_s$ be the isotropic Gaussian density with per-coordinate variance $s^2$.
At any positive noise scale $s$, define the noisy state $Y_s := X + sZ$ with law $P_s$ and smooth density $p_s = \mu * \phi_s$.
Write $\pi_s^y$ for the clean-data posterior law given $Y_s = y$ and $u_s(y) := s\nabla_y \log p_s(y)$ for the scaled score.
The exact conditional mean, or Tweedie denoiser \citep{efron2011tweedie,vincent2011connection}, is defined by
\begin{equation}
  D_s(y) := \E[X \mid Y_s = y] = y + s u_s(y).
  \label{eq:tweedie}
\end{equation}
Differentiating the exact denoiser links its Jacobian directly to the clean-data posterior covariance via
\begin{equation}
  \nabla D_s(y) = \mathsf{A}_s(y) := s^{-2}\cov_{\pi_s^y}(X) \succeq 0.
  \label{eq:jac-cov}
\end{equation}

\paragraph{Diffusion and flow-matching equivalence.}
Under Gaussian flow matching with independent coupling \citep{lipman2023flow,liu2023rectified,albergo2023interpolants}, the linear interpolant $X_t = (1-t)Z + tX$ has marginal velocity $v_t(x) = \E[X - Z \mid X_t = x]$.
Rescaling $Y_s = X_t/t$ with $s = (1-t)/t$ yields an exact bijection onto the diffusion family that preserves the clean posterior, with $D_s(y) = ty + (1-t)v_t(ty)$.

\paragraph{Unified one-step update.}
Advancing flow-matching time by one step lowers the effective noise scale to a target $r \in [0, s)$.
With the noise-scale ratio $a := r/s \in [0, 1)$, both a flow-matching Euler step and a deterministic diffusion update take the identical form
\begin{equation}
  F_a(y) := ay + (1-a)D_s(y) = y + (s-r)u_s(y).
  \label{eq:jump}
\end{equation}
At zero target noise, \eqref{eq:jump} reduces to Tweedie denoising and matches the final flow-matching Euler step.

We compare the true noisy marginal with its one-step pushforward $R_{s\to r} := (F_a)_\# P_s$, terminal law $Q_s := R_{s\to 0}$, and multi-step marginals.

\section{Geometry of Off-Support Artifacts}
\label{sec:geometry}

\begin{figure}[htbp]
  \centering
  \includegraphics[width=\textwidth,trim=0 2bp 0 2bp,clip]{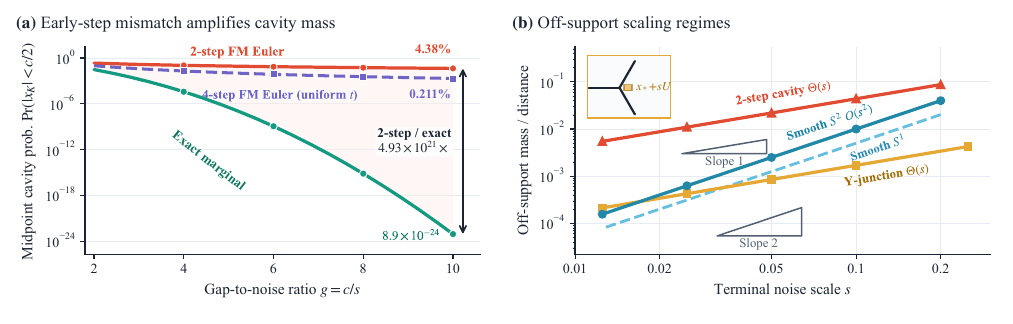}
  \caption{\textbf{Early-step cavity amplification and geometric error regimes.} (a)~On two symmetric modes, exact denoising from the true noisy marginal leaves exponentially small midpoint mass, whereas under two- and four-step Euler it decays only polynomially in the gap-to-noise ratio. (b)~Log-log scaling separates quadratic curvature bias from linear junction webbing and two-step cavity mass.}
  \label{fig:theory}
\end{figure}

We first locate where exact conditional-mean steps place probability mass and how coarse early steps amplify cavity mass (Section~\ref{sec:ldp}), then separate smooth, branching, and disconnected regimes (Section~\ref{sec:regimes}).

\subsection{Empty-Ball Large Deviations and Early-Step Amplification}
\label{sec:ldp}

For a noisy input $y$, the largest empty open ball meets the support at the nearest-point set $\Pi_M(y)$.
As noise vanishes, the posterior concentrates on this set, trapping conditional means in its convex hull at exponential cost in the squared radius.
For two points, the midpoint ball meets both at half the gap.
Sweeping this radius over finite supports recovers the alpha complex.
Intermediate steps retaining part of the input while mixing distinct nearest points enter cavities at strictly lower rate cost, amplifying off-support density exponentially.

\begin{theorem}[Empty-ball large deviations, alpha-complex sublevel sets, and cavity amplification]
\label{thm:ldp}
Let $\mu$ be a Borel probability measure on $\R^D$ with compact support $M = \supp\mu$, and fix $a \in [0, 1)$.
\begin{enumerate}
\setlength{\itemsep}{1pt}
\item \textbf{Unified empty-ball LDP.} As $s \downarrow 0$, $R_{s\to as}$ satisfies a large deviation principle (LDP) \citep{dembo2010large} at speed $s^{-2}$ with good rate function ($\inf\varnothing = +\infty$)
\begin{align*}
  I_{M,a}(w) = \tfrac{1}{2}\inf\bigl\{&d(y, M)^2 : \\
  &w \in ay + (1{-}a)\conv\Pi_M(y)\bigr\}.
\end{align*}
For $0 < a < 1$, every $w$ admits a unique $w = ay + (1-a)m$ with $m \in \conv\Pi_M(y)$, attaining $I_{M,a}(w) = d(y, M)^2/2$.
\item \textbf{Terminal support and alpha-complex sublevel sets.} At $a = 0$, every $s > 0$ gives $D_s(\R^D) = \relint\conv M$ and $\supp Q_s = \conv M$. Writing $I_M := I_{M,0}$, each sublevel set
\begin{equation*}
  \{w : I_M(w) \le \lambda\} = \bigcup_{d(y,M)\le\sqrt{2\lambda}} \conv\Pi_M(y)
\end{equation*}
coincides for finite $M$ in general position with the geometric realization of the alpha complex \citep{edelsbrunner1994alpha} at radius $\sqrt{2\lambda}$. If $s^2\log N(s) \to \lambda \in (0, \infty)$, $N(s)$ i.i.d.\ draws from $Q_s$ asymptotically hit any open set intersecting $\{I_M < \lambda\}$ and miss any closed set with $\inf I_M > \lambda$.
\item \textbf{Intermediate-step density amplification.} For $0 < a < 1$, let $w = a y + (1-a)m$ be the unique representation from~(1) and set $V_0(y, m) := d(y, M)^2 - \|y - m\|^2$. Then the smooth density $q_{s\to as}$ of $R_{s\to as}$ obeys, locally uniformly in $w \in \R^D$,
\begin{align*}
  &\lim_{s\downarrow 0} s^2\log\tfrac{q_{s\to as}(w)}{p_{as}(w)} = \Delta I_{M,a}(w) \\
  &\quad\ge \tfrac{1-a}{2a} V_0(y, m) + \tfrac{1-a}{2a^2} d(m, M)^2 \ge 0,
\end{align*}
where $\Delta I_{M,a}(w) := \frac{d(w, M)^2}{2a^2} - I_{M,a}(w)$.
Moreover, $\Delta I_{M,a}(w) > 0$ if and only if $V_0(y, m) > 0$.
\end{enumerate}
\end{theorem}

Because nearest points share the same distance to the input, the variance term in Part~(3) equals the variance of any distribution on them with that mean.
Intermediate steps thus amplify cavity density exponentially if and only if distinct nearest points mix.
For two separated modes, Part~(2) implies that the critical noise scale for finite draws to enter the midpoint cavity decays only with the square root of log sample size.

Theorem~\ref{thm:ldp} starts from the true noisy marginal, whereas coarse early steps depart from it.
Because initial noise is independent of data, the first Euler step shifts Gaussian noise directly onto the data mean.
On two symmetric modes, that mean lies on the midpoint boundary, and later steps stretch the surviving window by only a bounded factor.
When the mean lies on the medial axis, as in a centered triangle, step one centers noise there and step two lifts exponential suppression over its nearest-point hull.

\begin{proposition}[Arbitrary-step Euler barrier and two-step LDP]
\label{prop:twopoint}
Let $\Phi$ denote the standard normal CDF.
\begin{enumerate}
\setlength{\itemsep}{2pt}
\item \textbf{Two modes, arbitrary $K$ steps.} Let $\mu = \frac{1}{2}\delta_{-c} + \frac{1}{2}\delta_c$ with $c > 0$. Take any $K \ge 2$ and monotone FM Euler schedule $0 = t_0 < \dots < t_{K-1} < t_K = 1$ with scales $s_k = (1 - t_k)/t_k$ ($1 \le k \le K{-}1$), penultimate scale $s := s_{K-1}$, and gap-to-noise ratio $g := c/s$. Setting $\ell := \frac{1}{2}\log 3$, the midpoint event $|x_K| < c/2$ has exact-marginal probability
\begin{equation*}
  P_{\mathrm{exact}} = \Phi\!\bigl(-g + \tfrac{\ell}{g}\bigr) - \Phi\!\bigl(-g - \tfrac{\ell}{g}\bigr) \sim \frac{2}{\sqrt{6\pi}\,g} e^{-g^2/2},
\end{equation*}
whereas $K$-step Euler satisfies
\begin{align*}
  P_{K\text{-Euler}}
  &\ge 2\Phi\!\left(\frac{\ell}{gB}\right) - 1 \\
  &\ge 2\Phi\!\left(\frac{\ell}{g\bigl(1 + \frac{g^2}{2(K-1)}\bigr)^{K-2}}\right) - 1,
\end{align*}
where (with empty product $1$)
\begin{equation*}
  B := \prod_{k=1}^{K-2}\left(1 + \frac{c^2(s_k - s_{k+1})}{s_k^2 s_{k+1}}\right).
\end{equation*} Equality holds at $K = 2$, giving $P_{2\text{-Euler}} \sim \frac{\log 3}{\sqrt{2\pi}\,g}$. Moreover, $-\log P_{K\text{-Euler}} = \log g + \log B + O(1)$ uniformly over schedules as $g \to \infty$, so any positive exponential rate on the $g^2$ scale requires $K = \Omega(g^2)$ steps, and matching exponent $1/2$ requires $K/g^2 \to \infty$.
\item \textbf{General support, two steps.} Let $\mu$ be any Borel probability measure on $\R^D$ with finite first moment, support $M$, and mean $\bar x = \E[X]$. Under the two-step schedule $0 \to 1/(1+s) \to 1$, the terminal Euler law $Q_s^{\mathrm{2E}} = (D_s)_\#\mathcal{N}(\bar x, s^2 I_D)$ satisfies an LDP at speed $s^{-2}$ with good rate function
\begin{equation*}
  I_M^{\mathrm{2E}}(w) = \tfrac{1}{2}\inf\bigl\{\|y - \bar x\|^2 : w \in \conv\Pi_M(y)\bigr\},
\end{equation*}
and zero-rate set $\{I_M^{\mathrm{2E}} = 0\} = \conv\Pi_M(\bar x)$.
\end{enumerate}
\end{proposition}

At fixed step count, shrinking only the terminal noise scale leaves polynomially decaying cavity mass.
Terminal refinement alone therefore cannot erase artifacts seeded by coarse early steps, as confirmed in Section~\ref{sec:e1} and Figure~\ref{fig:theory}a (proofs in Appendix~\ref{app:thm1}).

\subsection{Three Geometric Regimes of Conditional Averaging}
\label{sec:regimes}

Even under the true noisy marginal, off-support distance reflects local geometry.
On a smooth surface like a sphere, curvature induces only quadratic normal bias.
At a branching Y-junction, local rescaling reveals a weighted tangent cone \citep{zhao2026weighted} whose arms pull outputs to linear distance with polynomial mass.
Between separated clusters, midpoint averaging spans the gap with exponentially small mass.
Theorem~\ref{thm:regimes} formalizes these regimes via Federer's reach \citep{federer1959curvature} and the second fundamental form.

\begin{theorem}[Three geometric regimes of conditional averaging]
\label{thm:regimes}
Under the setup of Section~\ref{sec:setup}, the following hold.
\begin{enumerate}
\setlength{\itemsep}{2pt}
\item \textbf{Smooth single branch.} Let $M$ be a compact boundaryless embedded $C^3$ $d$-manifold with reach $r_{\mathrm{reach}} > 0$ and principal curvatures bounded in magnitude by $\kappa$, carrying $\mu = f\,\mathcal{H}^d|_M$ with positive $C^1$ density $f$. Fix $c_0 \in (0, 1)$. Uniformly for $d(y, M) \le c_0\min(r_{\mathrm{reach}}, 1/\kappa)$, writing $\Pi_M(y) = \{p\}$ and \mbox{$n = y - p$},
\begin{equation*}
  d(D_s(y), M) = \frac{s^2}{2}\bigl\|\tr\bigl((I - S_n)^{-1}\mathrm{II}_p\bigr)\bigr\| + o(s^2),
\end{equation*}
where $S_n$ is the shape operator along $n$ defined by $\langle S_n u, v\rangle = \langle n, \mathrm{II}_p(u, v)\rangle$ and $\tr$ contracts tangent indices, giving bias $O(\kappa s^2)$. Near the manifold ($n \to 0$), the leading normal displacement simplifies to $s^2 H_M(p)/2$ with mean-curvature vector $H_M = \tr\mathrm{II}$, while the density gradient $\nabla_M \log f(p)$ enters tangentially at the same quadratic order.
\item \textbf{Branching singularity.}\hspace{0.35em plus 0.45em}At $x_* \in M$, suppose $\mu(B(x_*, r)) = O(r^d)$ as $r \downarrow 0$ and $s^{-d}\mu(x_* + s\,\cdot)$ converges vaguely to a nonzero $d$-homogeneous Radon measure $\nu$. Assume $(M - x_*)/s$ converges locally in Hausdorff distance to the tangent cone $C = \supp\nu$, and let $p_\nu := \phi_1 * \nu$ and $D_\nu$ be its unit-scale density and exact denoiser. For any bounded open set $U$ with $d(U, C) > 0$ such that $D_\nu^{-1}(U)$ has positive measure under $p_\nu\,\dd z$ and $D_\nu^{-1}(\partial U)$ has measure zero,
\begin{equation*}
  \lim_{s\downarrow 0} s^{-d} Q_s(x_* + sU) = \int_{D_\nu^{-1}(U)} p_\nu(z)\,\dd z \in (0, \infty).
\end{equation*}
Outputs in $x_* + sU$ lie at distance $\Theta(s)$ from $M$, forming an off-support region whose mass $\Theta(s^d)$ scales linearly in $s$ on curve networks.
\item \textbf{Separated modes.} Let $M = M_1 \cup M_2$ for compact sets with gap $\Delta = d(M_1, M_2) > 0$ and $\diam(M_i) \le C_0\Delta$. For any fixed open cavity $G$ with $d(G, M) \ge c_1\Delta > 0$ and $\inf_G I_M \le C_1\Delta^2$, every denoised point in $G$ lies at distance $\Theta(\Delta)$ from $M$ and \mbox{$Q_s(G) = \exp[-\Theta(\Delta^2/s^2)]$}. For the midpoint $v$ of a closest pair between $M_1$ and $M_2$ and $0 < \rho, \beta < 1/2$,
\begin{multline*}
  \lim_{s\downarrow 0} s^2\log P_s\bigl\{y : D_s(y) \in B(v, \rho\Delta), \\
  \min_{i=1,2}\pi_s^y(M_i) > \beta\bigr\} = -\frac{\Delta^2}{8}.
\end{multline*}
\end{enumerate}
\end{theorem}

Theorem~\ref{thm:regimes} explains why curvature heuristics misclassify artifacts.
Along a smooth curved sheet, posterior uncertainty stays mostly tangential and off-support bias is second order (Figure~\ref{fig:theory}b).
At junctions and between modes, competing branches split the posterior across voids and drive normal variance up to the gap scale (proof in Appendix~\ref{app:thm2}).
Next, we turn this covariance into an exact density-ratio identity and a derivative-free support-distance bound.

\section{Density Control and Derivative-Free Stein Bounds}
\label{sec:stein}

\subsection{Global Invertibility and One-Step Density-Ratio Control}
\label{sec:density}

Combining a positive fraction of the input with the gradient of a convex potential makes any intermediate step globally invertible for \emph{any} measure without compactness or moment assumptions.
Its density mismatch splits into Jacobian contraction and posterior disagreement, both governed by posterior covariance.

\begin{theorem}[Global diffeomorphism and exact density-ratio identity]
\label{thm:density}
Let $\mu$ be any Borel probability measure on $\R^D$, and take $0 < r < s$ with $a = r/s \in (0, 1)$ and $b = (s-r)/r$. Then $F_a : \R^D \to \R^D$ is a global $C^\infty$ diffeomorphism with $a^{-1}$-Lipschitz inverse. Writing $w = F_a(y)$, $T_s := \tr\mathsf{A}_s$, and suppressing $y$ on the right, the pushforward density $q_{s\to r}$ of $R_{s\to r}$ satisfies, at every $y \in \R^D$,
\begin{align*}
  \log\tfrac{q_{s\to r}(w)}{p_r(w)} &= (b + \tfrac{b^2}{2}) T_s \\
  &\quad - \log\det(I_D + b\mathsf{A}_s) - \KL(\pi_s^y \,\|\, \pi_r^w) \\
  &\le \tfrac{b^2}{2}\bigl(T_s + \tr(\mathsf{A}_s^2)\bigr) \le \tfrac{b^2}{2}(T_s + T_s^2).
\end{align*}
\end{theorem}

Across any strictly decreasing positive schedule from an absolutely continuous marginal, Theorem~\ref{thm:density} telescopes pointwise and decomposes finite terminal Kullback--Leibler (KL) divergence into one-step posterior-covariance increments (Appendix~\ref{app:thm3}).

\subsection{Derivative-Free Support-Distance Bound and Estimator}
\label{sec:stein-cert}

Direct divergence estimation requires Jacobians or Hutchinson traces \citep{hutchinson1989stochastic}.
Since clean samples lie on the support, their expected squared distance to a candidate point upper-bounds its squared support distance.
Gaussian integration by parts \citep{stein1981estimation} evaluates this second moment from forward denoiser queries alone, turning posterior variance into an exact population distance bound and a practical finite-probe estimator.

\begin{theorem}[Population support-distance bound and finite-probe error]
\label{thm:stein}
Under the compact-support setup of Section~\ref{sec:setup}, fix $s \ge 0$, $\eta > 0$, $\tau := \sqrt{s^2 + \eta^2}$, and $\xi \sim \mathcal{N}(0, I_D)$ independent of $(y, z)$, and set $Y := y + \eta\xi$.
\begin{enumerate}
\setlength{\itemsep}{2pt}
\item \textbf{Exact population bound.} Defining
\begin{equation}
  \begin{aligned}
    \mathcal{C}_{s,\eta}(y, z) &:= \E_\xi\bigl[\|D_\tau(Y) {-} z\|^2 + \tfrac{\tau^2}{\eta}\xi^\top\!(D_\tau(Y) {-} z)\bigr] \\
    &= \E_\xi \E_{\pi_\tau^Y}\|X - z\|^2 \ge d(z, M)^2,
  \end{aligned}
  \label{eq:stein-cert}
\end{equation}
we have $\lim_{\eta\downarrow 0} \mathcal{C}_{s,\eta}(y, z) = V_s(y) + \|D_s(y) - z\|^2$ at fixed $s > 0$, where $V_s(y) = s^2 T_s(y)$ is the total posterior variance.
\item \textbf{Pointwise estimation error.} Fix any $(y, z)$ with $M \cup \{z\} \subseteq B(0, H/2)$ and any denoiser $\widetilde{D}_\tau : \R^D \to \R^D$ with finite local probe error $e_\eta(y) := \bigl(\E_\xi\|\widetilde{D}_\tau(Y) - D_\tau(Y)\|^2\bigr)^{1/2} < \infty$. Averaging the integrand in~\eqref{eq:stein-cert}, with $\widetilde{D}_\tau$ replacing $D_\tau$, over $K_{\mathrm{mc}}$ independent antithetic Gaussian pairs $\pm\xi_i$ yields $\widehat{\mathcal{C}}_{s,\eta}(y, z)$ obeying
\begin{align*}
  \E\bigl|\widehat{\mathcal{C}}_{s,\eta} - \mathcal{C}_{s,\eta}\bigr|
  &\le e_\eta(y)^2 + \Bigl(2H + \frac{\tau^2\sqrt{D}}{\eta}\Bigr)e_\eta(y) \\
  &\quad + \sqrt{\frac{2H^4 + 2\tau^4 D H^2/\eta^2}{K_{\mathrm{mc}}}}.
\end{align*}
\end{enumerate}
\end{theorem}

Under the exact field, this population functional upper-bounds squared support distance, while its antithetic average provides an inference-time estimator controlled by local denoiser fidelity (Appendix~\ref{app:thm3}).
Centering probes at the candidate point minimizes the variance multiplier and cancels normal noise on smooth manifolds, yielding \emph{Self-Stein}.

\begin{corollary}[Sample-centered Self-Stein functional]
\label{cor:self-stein}
For any terminal candidate $z$ chosen independently of $\xi \sim \mathcal{N}(0, I_D)$ and any $\tau > 0$, writing $\mathcal{C}_\tau(z) := \mathcal{C}_{0,\tau}(z, z)$,
\begin{equation}
  \begin{aligned}
    \mathcal{C}_\tau(z) &= \E_\xi\bigl[\|D_\tau(z {+} \tau\xi) {-} z\|^2 + \tau\xi^\top\!(D_\tau(z {+} \tau\xi) {-} z)\bigr] \\
    &= \E_\xi \E_{\pi_\tau^{z+\tau\xi}}\|X - z\|^2 \ge d(z, M)^2.
  \end{aligned}
  \label{eq:self-stein}
\end{equation}
\textbf{(i) Minimal variance multiplier.} Among all fixed-$\tau$ estimators in Theorem~\ref{thm:stein}, setting $\eta = \tau$ minimizes the variance multiplier $\tau^2/\eta$ to $\tau$, reducing $(\tau^2/\eta)^2$ by a factor of $1 + (s/\eta)^2$ relative to any $\eta < \tau$.
\textbf{(ii) Pointwise off-support validity.} For any candidate $z \in \R^D$ (even off $M$) with $M \cup \{z\} \subseteq B(0, H/2)$, Theorem~\ref{thm:stein}(2) holds at $(z, z)$ with multiplier $\tau$ and local probe error $e_\tau(z) = \bigl(\E_\xi\|\widetilde{D}_\tau(z + \tau\xi) - D_\tau(z + \tau\xi)\|^2\bigr)^{1/2}$.
\textbf{(iii) Intrinsic-dimension and curved-manifold scaling.} On a flat $d$-dimensional affine subspace $M$ containing $z$, equipped with improper uniform measure $\mathcal{H}^d|_M$ and Gaussian-normalized posterior, normal perturbations cancel identically and $\mathcal{C}_\tau(z) = 2d\tau^2$ regardless of $D$. Under the compact $C^3$ $d$-manifold assumptions of Theorem~\ref{thm:regimes}(1), $\mathcal{C}_\tau(z) = 2d\tau^2 + o(\tau^3)$ uniformly on $M$, improving to $O(\tau^4)$ for $f \in C^2$. Both curvature and density gradients cancel through third order.
\end{corollary}

Dropping the Stein term leaves the displacement score $\mathcal{D}_\tau(z) := \E_\xi\|D_\tau(z + \tau\xi) - z\|^2$, where $\mathcal{C}_\tau = \mathcal{D}_\tau + \mathcal{S}_\tau$ and $\mathcal{S}_\tau(z) := \E_\xi[V_\tau(z + \tau\xi)] \ge 0$.
At the center of a symmetric cross, opposing denoiser pulls cancel, collapsing displacement while variance stays at the squared cavity radius.

\begin{proposition}[Necessity of the Stein term]
\label{prop:stein-nec}
For any $\mu$ centrally symmetric about $z$ with $\supp\mu \subseteq \overline B(z, c)$ and any $\tau > 0$,
\begin{equation*}
  \mathcal{D}_\tau(z) \le \frac{c^2}{\tau^2}\mathcal{S}_\tau(z), \qquad
  \mathcal{D}_\tau(z) \le \frac{c^2}{c^2 + \tau^2}\mathcal{C}_\tau(z).
\end{equation*}
For the uniform $m$-axis cavity $\mu = \frac{1}{2m}\sum_{j=1}^m(\delta_{ce_j} + \delta_{-ce_j})$ along standard basis vectors $e_j \in \R^D$, $\mathcal{C}_\tau(0) = c^2 = d(0, M)^2$ identically for all $1 \le m \le D$ and $c, \tau > 0$, whereas
\begin{equation*}
  \mathcal{D}_\tau(0) \le \min\!\left\{\frac{c^4}{c^2 + \tau^2},\; \frac{c^2}{2m}\bigl(e^{2c^2/\tau^2} - 1\bigr)\right\}.
\end{equation*}
\end{proposition}

Thus no finite rescaling of the displacement score bounds squared support distance, and any Stein weight below one breaks the cavity bound.
Corollary~\ref{cor:self-stein}(iii) and Proposition~\ref{prop:stein-nec} separate smooth manifolds from cavities wider than the on-manifold baseline independently of ambient dimension, density, or mode count.
This invariance enables road-to-neuron transfer without retuning and dimension-scaled thresholds for 3D solids.

\subsection{Inference-Time Algorithms}
\label{sec:algos}

Antithetic probe pairs cancel the linear offset and evaluate all perturbed queries per candidate in one batched pass (Algorithm~\ref{alg:stein}).
For monotone denoisers, paired probes are nonnegative, their Stein term equals a path-averaged posterior covariance, and under the exact denoiser their variance never exceeds an unpaired draw.
At fixed positive noise scale in Theorem~\ref{thm:stein}, each pair converges in mean square as probe scale vanishes to Hutchinson's quadratic form with finite variance (Appendix~\ref{app:thm3}).
\begin{algorithm}[htbp]
\caption{Antithetic Self-Stein Estimator}
\label{alg:stein}
{\small
\begin{algorithmic}[1]
\STATE {\bfseries Input:} denoiser $\widetilde{D}_\tau$, candidates $\{z_j\}$, scale $\tau{>}0$, pairs $K_{\mathrm{mc}}$
\STATE Draw $\xi_{j,1}, \dots, \xi_{j,K_{\mathrm{mc}}} \stackrel{\text{i.i.d.}}{\sim} \mathcal{N}(0, I_D)$, independent of $\{z_j\}$
\STATE Query $d_{j,i}^+ \leftarrow \widetilde{D}_\tau(z_j + \tau\xi_{j,i})$, $d_{j,i}^- \leftarrow \widetilde{D}_\tau(z_j - \tau\xi_{j,i})$
\STATE {\raggedright $\widehat{\mathcal{C}}_\tau(z_j) \leftarrow \frac{1}{2K_{\mathrm{mc}}} \sum_i \bigl[\|d_{j,i}^+{-}z_j\|^2 + \|d_{j,i}^-{-}z_j\|^2 + \tau\xi_{j,i}^\top (d_{j,i}^+{-}d_{j,i}^-)\bigr]$\par}
\STATE {\bfseries Output:} scores $\{\widehat{\mathcal{C}}_\tau(z_j)\}$
\end{algorithmic}}
\end{algorithm}
\textbf{Post-hoc sample filtering} shares density-ordered landmark thinning across all curve-network baselines, probes only a fifth to a third of candidates, and rejects points above a fixed multiple of the on-manifold baseline without resampling.
Surface filters likewise share candidate oversampling, capped thinning, and sparse-tail probing on one-eighth of samples before uniform trimming, keeping total NFE matched (Appendix~\ref{app:exp}).

\textbf{Best-of-$K$ selection} draws few-step candidates in parallel and selects the lowest-score rollout in one extra pass.
This keeps sequential depth fixed regardless of pool size while preserving mode diversity.

\section{Experiments}
\label{sec:exp}

\begin{table}[htbp]
\caption{Mean performance on real curve networks ($d=1$, $N=4{,}096$) across 4 OpenStreetMap (OSM) urban road tiles and 24 Allen 3D neurons. Best off-support error rates at $\le 33$ NFE are \textbf{bold}.}
\label{tab:e2-real}
\centering
\fontsize{7.8}{9.2}\selectfont
\setlength{\tabcolsep}{2.8pt}
\begin{tabular}{l r rrr p{8pt} r rrrr}
\toprule
& \multicolumn{4}{c}{OSM Roads ($D=2$, 12 models)} & & \multicolumn{5}{c}{Allen 3D Neurons ($D=3$, 24 models)} \\
\cmidrule(lr){2-5}\cmidrule(lr){7-11}
Method & NFE & Cav.\,\%$\downarrow$ & Bridge\,\%$\downarrow$ & Short\,\%$\uparrow$ & & NFE & Cav.\,\%$\downarrow$ & Web.\,\%$\downarrow$ & Bridge\,\%$\downarrow$ & Tip\,\%$\uparrow$ \\
\midrule
\emph{Data (i.i.d. ref.)} & 0.0 & 0.00 & 0.09 & 100.0 & & 0.0 & 0.00 & 0.00 & 0.09 & 100.0 \\
\midrule
\textbf{PF-ODE Heun} & 33.0 & 1.30 & 0.85 & 99.9 & & 33.0 & 2.53 & 1.24 & 1.22 & 99.8 \\
\variant Smaller $s_{\min}$ ($0.25\times$) & 25.0 & 2.15 & 1.01 & 100.0 & & 25.0 & 3.96 & 1.85 & 1.59 & 100.0 \\
\variant Extra denoising step & 26.0 & 0.44 & 0.41 & 99.8 & & 26.0 & 0.94 & 0.45 & 0.37 & 98.1 \\
\addlinespace[2.5pt]
\variant Density filter ($5\%$) & 25.0 & \textbf{0.00} & 0.16 & 98.5 & & 25.0 & 0.22 & 0.11 & \textbf{0.08} & 99.4 \\
\variant Divergence filter (VJP) & 25.8 & 0.40 & 0.48 & 99.6 & & 26.2 & 0.69 & 0.27 & 0.28 & 97.8 \\
\rowcolor{oursrow}
\steinnoext{8} & 28.4 & 0.01 & \textbf{0.10} & 99.7 & & 30.1 & \textbf{0.03} & 0.02 & 0.10 & 97.7 \\
\rowcolor{oursrow}
\steinrow{4} & 27.6 & 0.03 & 0.17 & 99.1 & & 27.7 & 0.08 & 0.02 & \textbf{0.08} & 96.4 \\
\rowcolor{oursrow}
\steinrow{8} & 29.1 & 0.01 & 0.11 & 98.9 & & 29.7 & \textbf{0.03} & \textbf{0.01} & 0.10 & 95.3 \\
\midrule
\textbf{FM Euler} & 33.0 & 1.96 & 1.02 & 100.0 & & 33.0 & 3.38 & 1.79 & 1.74 & 99.7 \\
\rowcolor{oursrow}
\steinrow{4} & 35.7 & 0.00 & 0.14 & 99.3 & & 35.8 & 0.06 & 0.02 & 0.07 & 96.5 \\
\bottomrule
\end{tabular}\par
\vspace{1pt}
{\raggedright\scriptsize All rows share $0.83\,s_{\min}$ thinning. Heun filters use 25-NFE base (``no extra'' omits the extra step in Ours; timings in Appendix~\ref{app:exp}); FM + Self-Stein uses 33-NFE base. Cav.\,\%: ${>}2s_{\min}$. Web.\,\%: near forks. Bridge\,\%: false bridges.\par}
\end{table}

We verify exact analytic predictions and evaluate learned models on curve networks, perforated 3D solids, and 64D robotic control.
Baselines use probability-flow ODE (PF-ODE), reverse SDE, or FM Euler schedules to floor $s_{\min}$, with Self-Stein at $\tau = s_{\min}$.
Reported number of function evaluations (NFE) counts steps, extra denoising, vector-Jacobian products (VJPs), Stein probes, and rollouts (Appendix~\ref{app:exp}).

\begin{figure}[htbp]
  \centering
  \includegraphics[width=\textwidth,trim=0 2bp 0 2bp,clip]{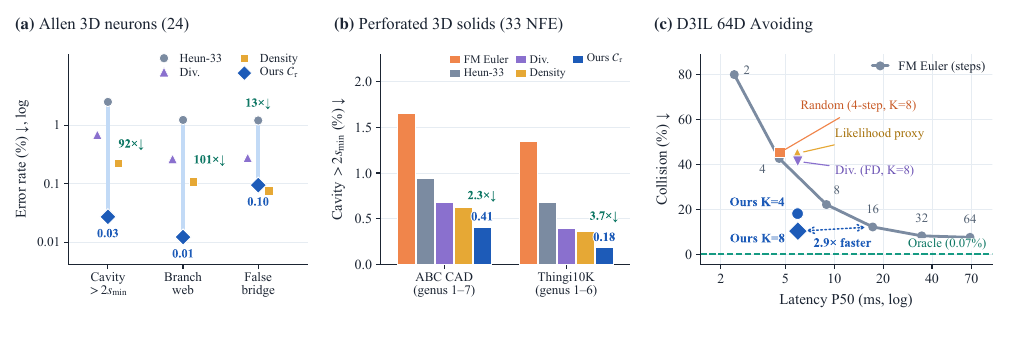}
  \caption{\textbf{Cross-domain quantitative comparison.} (a)~Error reductions across 24 Allen 3D neurons using the 2D road threshold without retuning (Self-Stein, $K_{\mathrm{mc}}{=}8$). (b)~Off-surface cavity rates on 24 ABC CAD and 24 Thingi10K parts at 33 NFE ($K_{\mathrm{mc}}{=}8$). (c)~Real-time latency versus collision rate on 64D D3IL Avoiding.}
  \label{fig:frontier}
\end{figure}

\subsection{Exact Analytic Verification}
\label{sec:e1}

Table~\ref{tab:app-e1} verifies our exact-field predictions across all regimes before we evaluate learned denoisers below.
On two symmetric modes, two-step and uniform four-step Euler retain far more cavity mass than the exact marginal (Figure~\ref{fig:theory}a).
Every schedule obeys Proposition~\ref{prop:twopoint}(1)--(2), and on a triangle two-step scaled log mass approaches zero instead of the negative exact rate.
Three- and four-atom mixtures match Theorem~\ref{thm:ldp}(3), vanishing in interiors and staying positive on mixed simplices.
Empirical slopes on circles, spheres, and Y-junctions separate quadratic curvature bias from linear webbing (Figure~\ref{fig:theory}b).
Theorems~\ref{thm:density} and~\ref{thm:stein}(1), four-step KL telescoping, and heavy-tailed Cauchy priors hold to machine precision.
Self-Stein relative error decays quadratically on non-uniform circles and spheres, confirming curvature and density-gradient cancellation (Figure~\ref{fig:app-osm-cavity}c).
Inside multi-axis cavities, Self-Stein stays at squared support distance while displacement-only scores collapse, raising matched-recall detection from under one percent to over half on eight-axis voids (Figure~\ref{fig:app-osm-cavity}b, Table~\ref{tab:app-no-stein}).
Exact antithetic probes stay nonnegative and converge to the Hutchinson variance limit, whereas unpaired probes often turn negative.

\subsection{Curve Networks, Roads, and 3D Neurons}
\label{sec:e2}

\begin{table}[htbp]
\caption{Perforated 3D solids (closed manifolds, $d=2$, $N=8{,}192$, $33$ NFE per part). Best off-support error rates are \textbf{bold}.}
\label{tab:e3-solids}
\centering
\fontsize{8}{9.4}\selectfont
\setlength{\tabcolsep}{5.8pt}
\begin{tabular}{l rrr p{10pt} rrr}
\toprule
& \multicolumn{3}{c}{ABC CAD (24 parts, genus 1--7)} & & \multicolumn{3}{c}{Thingi10K (24 parts, genus 1--6)} \\
\cmidrule(lr){2-4}\cmidrule(lr){6-8}
Method & Cavity\,\%$\downarrow$ & Intrusion\,\%$\downarrow$ & Thin\,\%$\uparrow$ & & Cavity\,\%$\downarrow$ & Intrusion\,\%$\downarrow$ & Thin\,\%$\uparrow$ \\
\midrule
Reverse SDE & 1.20 & 0.313 & 89.47 & & 0.90 & 0.242 & 90.28 \\
\addlinespace[2.5pt]
\textbf{PF-ODE Heun} & 0.94 & 0.259 & 89.70 & & 0.68 & 0.189 & 90.35 \\
\variant Smaller $s_{\min}$ ($0.5\times$) & 1.41 & 0.392 & 87.76 & & 1.07 & 0.282 & 88.38 \\
\variant Extra denoising step & 0.50 & 0.146 & 89.89 & & 0.34 & 0.106 & 90.46 \\
\variant Density filter & 0.62 & 0.148 & 88.07 & & 0.36 & 0.105 & 88.77 \\
\variant Divergence filter (VJP) & 0.68 & 0.199 & 91.38 & & 0.40 & 0.132 & 91.87 \\
\rowcolor{oursrow}
\steinrow{8} & \textbf{0.41} & \textbf{0.105} & 90.09 & & \textbf{0.18} & \textbf{0.067} & 90.64 \\
\midrule
\textbf{FM Euler} & 1.65 & 0.450 & 88.93 & & 1.35 & 0.337 & 89.75 \\
\rowcolor{oursrow}
\steinrow{4} & 0.60 & 0.163 & 89.65 & & 0.37 & 0.117 & 90.40 \\
\bottomrule
\end{tabular}\par
\vspace{1pt}
{\raggedright\scriptsize Cav.\,\%: ${>}2s_{\min}$. Intrusion\,\%: hole points. Thin\,\%: thin-wall recall. All rows match 33 NFE (shared tail screen and timings in Appendix~\ref{app:exp}).\par}
\end{table}

We train residual Fourier score networks on four OpenStreetMap (OSM) city tiles \citep{boeing2017osmnx} and 24 Allen Cell Types 3D neurons \citep{gouwens2019allen}.
By Corollary~\ref{cor:self-stein}(iii), we transfer the 2D OSM threshold to human and mouse neurons without retuning.
On OSM grids, Self-Stein cuts cavities and bridges near the i.i.d.\ reference at a fraction of VJP latency (Table~\ref{tab:e2-real}, Figures~\ref{fig:hero}a and~\ref{fig:app-osm-cavity}a).
Omitting the optional extra denoising step isolates the Stein filter on the shared thinning graph, cutting cavities far beyond extra denoising alone while preserving short streets and neuronal tips (Table~\ref{tab:e2-real}).
The optional extra denoising step further trims webbing while slightly contracting branch tips.
Shrinking the noise floor $s_{\min}$ at fixed step budget increases cavities as intermediate steps coarsen.
On Allen 3D neurons, the transferred threshold suppresses cavities and bridges while curbing webbing across human and mouse arbors (Figures~\ref{fig:hero}b, \ref{fig:frontier}a, and~\ref{fig:app-allen}).
Pairing Self-Stein with FM Euler gives comparable gains across both species.

\subsection{Perforated 3D Solids}
\label{sec:e3}

Using a threshold scaled above the planar baseline (Corollary~\ref{cor:self-stein}(iii)), we evaluate hole-intrusion removal and thin-wall retention on watertight ABC \citep{koch2019abc} and Thingi10K \citep{zhou2016thingi10k} parts at matched NFE.
Across both suites (Table~\ref{tab:e3-solids}, Figures~\ref{fig:hero}c and~\ref{fig:frontier}b), Self-Stein achieves the lowest cavity and intrusion rates, outperforming extra denoising and cutting tail distance versus PF-ODE Heun. FM + Self-Stein likewise improves substantially upon FM Euler.
Through curvature cancellation, Self-Stein preserves thin ribs that density filtering erodes at half the VJP latency (Figure~\ref{fig:app-thingi}).

\subsection{64D Multimodal Robotic Obstacle Avoidance}
\label{sec:e4}

\begin{table}[htbp]
\caption{D3IL Avoiding 64D in the real-time regime ($<10\,$ms median latency; 3 seeds, 512 decisions, mean $\pm$ SD; 2--64-step Euler latency curve in Figure~\ref{fig:frontier}c). Rerankers share $K$ four-step FM candidates. Lowest non-oracle collision rate is \textbf{bold}.}
\label{tab:e4-d3il}
\centering
\fontsize{8.5}{10}\selectfont
\setlength{\tabcolsep}{5.5pt}
\begin{tabular}{l r r r r r}
\toprule
Method & NFE & Depth & Coll.\,\%$\downarrow$ & Modes$\uparrow$ & P50\,ms$\downarrow$ \\
\midrule
FM Euler (4-step) & 4 & 4 & \pmval{42.6}{3.5} & 24.0 & 4.57 \\
FM Heun (4/5-step) & 8.5 & 8.5 & \pmval{22.3}{0.7} & 24.0 & 8.90 \\
\midrule
Random ($K{=}8$, 4-step) & 32 & 4 & \pmval{45.2}{2.0} & 23.7 & 4.61 \\
Random ($K{=}8$, 8-step) & 64 & 8 & \pmval{21.0}{2.1} & 24.0 & 8.95 \\
Likelihood proxy ($K{=}8$) & 64 & 5 & \pmval{44.9}{7.8} & 11.7 & 5.92 \\
Divergence (FD, $K{=}8$) & 64 & 5 & \pmval{41.3}{2.2} & 24.0 & 5.95 \\
\midrule
\rowcolor{oursrow}
Ours: Self-Stein ($K{=}4$) & 32 & 5 & \pmval{18.1}{4.5} & 24.0 & 5.94 \\
\rowcolor{oursrow}
Ours: Self-Stein ($K{=}8$) & 64 & 5 & \textbf{\pmval{10.3}{2.3}} & 24.0 & 5.96 \\
\midrule
\emph{Oracle coll.\ ($K{=}8$, ref.)} & 32 & 4 & \pmval{\phantom{0}0.1}{0.1} & 24.0 & 5.16 \\
\bottomrule
\end{tabular}\par
\vspace{2pt}
{\raggedright\scriptsize Depth: sequential calls. Coll.\,\%: collision rate. Modes: routes\,/\,24. P50\,ms: median latency. $K_{\mathrm{mc}}{=}2$. FD: finite-diff.\ div. Proxy: mean $\|v_{t_\tau}\|^2$.\par}
\end{table}

We test best-of-$K$ selection on D3IL Avoiding \citep{jia2024d3il} with unobserved obstacles, ranking rollouts in one batched pass at fixed depth.
Across the pool (Table~\ref{tab:e4-d3il}, Figures~\ref{fig:hero}d and~\ref{fig:frontier}c), random selection crosses obstacles and finite-difference divergence offers weak suppression.
Likelihood-proxy ranking leaves collisions near random while collapsing route entropy, whereas eight-candidate Self-Stein cuts collisions over fourfold and retains all routes.
It nearly halves demonstration distance versus random selection, halves collisions versus low-latency Heun, and beats sixteen-step Euler at one-third latency (Figure~\ref{fig:frontier}c).

\section{Related Work}
\label{sec:related}

\paragraph{Few-step samplers and mode interpolation.}
DDIM \citep{song2021ddim}, EDM \citep{karras2022edm}, DPM-Solver \citep{lu2022dpm}, and flow matching \citep{lipman2023flow,liu2023rectified,albergo2023interpolants} accelerate sampling.
\citet{aithal2024understanding} link hallucinations to mode interpolation and filter trajectories by intermediate variance, whereas we score terminal clouds and short rollouts directly.
Unifying diffusion and flow matching, we explain why coarse early steps amplify cavity mass via empty-ball large deviations, a symmetric-mode quadratic Euler barrier, and an exact density-ratio identity.

\paragraph{Manifold geometry and sampling theory.}
Convergence bounds control global distances or divergences \citep{pidstrigach2022score,debortoli2022convergence,chen2023sampling,chen2026highaccuracy}.
Geometric score analyses study manifold structure \citep{kadkhodaie2024generalization,stanczuk2024dimension,ventura2025geometric,diepeveen2025pullback,kharitenko2026landing,li2026geometry} alongside local singularities, boundaries, and support recovery \citep{sakamoto2024tubular,brosse2026boundary,zhao2026weighted,alieva2026support}.
We instead locate finite-step off-support mass and characterize its scaling across smooth, branching, and disconnected supports.

\paragraph{Posterior covariance and Stein estimators.}
Tweedie's formula \citep{efron2011tweedie} links posterior covariance to the denoiser Jacobian, often estimated via Hutchinson traces \citep{hutchinson1989stochastic} or extra variance heads.
Using Stein's identity \citep{stein1981estimation}, our derivative-free functional bounds squared support distance in expectation, stays invariant to ambient dimension and curvature through third order, and recovers Hutchinson's form as probe scale vanishes.

\section{Conclusion}
\label{sec:conclusion}

Few-step diffusion and Gaussian flow matching create off-support artifacts when competing support points pull conditional-mean steps into voids, inflating posterior covariance.
Our unified analysis links empty-ball large deviations, a symmetric-mode Euler barrier, and three regimes via a telescoping density-ratio identity for arbitrary measures.
Built from this covariance, our derivative-free Stein functional bounds squared support distance, removes dimension and curvature bias through third order, and avoids displacement-only blind spots.
Across curve networks, perforated 3D solids, and robotics, its finite-probe estimator suppresses intrusions within matched sampling or reranking budgets without retraining, while preserving structure and diversity.

\bibliographystyle{plainnat}
\bibliography{references}

\begin{thebibliography}{36}
\providecommand{\natexlab}[1]{#1}
\providecommand{\url}[1]{\texttt{#1}}
\expandafter\ifx\csname urlstyle\endcsname\relax
  \providecommand{\doi}[1]{doi: #1}\else
  \providecommand{\doi}{doi: \begingroup \urlstyle{rm}\Url}\fi

\bibitem[Aithal et~al.(2024)Aithal, Maini, Lipton, and
  Kolter]{aithal2024understanding}
Sumukh~K. Aithal, Pratyush Maini, Zachary~C. Lipton, and J.~Zico Kolter.
\newblock Understanding hallucinations in diffusion models through mode
  interpolation.
\newblock In \emph{Advances in Neural Information Processing Systems},
  volume~37, pages 134614--134644, 2024.

\bibitem[Albergo and Vanden-Eijnden(2023)]{albergo2023interpolants}
Michael~S. Albergo and Eric Vanden-Eijnden.
\newblock Building normalizing flows with stochastic interpolants.
\newblock In \emph{International Conference on Learning Representations}, 2023.

\bibitem[Alieva et~al.(2026)Alieva, Iyer, Novikov, and
  Ryzhik]{alieva2026support}
Ayya Alieva, Gautam Iyer, Alexei Novikov, and Lenya Ryzhik.
\newblock Support recovery of diffusion models under the manifold hypothesis.
\newblock \emph{arXiv preprint arXiv:2611.18738}, 2026.

\bibitem[Boeing(2017)]{boeing2017osmnx}
Geoff Boeing.
\newblock {OSMnx}: New methods for acquiring, constructing, analyzing, and
  visualizing complex street networks.
\newblock \emph{Computers, Environment and Urban Systems}, 65:\penalty0
  126--139, 2017.

\bibitem[Brosse and Dalalyan(2026)]{brosse2026boundary}
Nicolas Brosse and Arnak~S. Dalalyan.
\newblock Boundary-layer asymptotics for {G}aussian-smoothed singular measures.
\newblock \emph{arXiv preprint arXiv:2607.04514}, 2026.

\bibitem[Chen et~al.(2026)Chen, Chewi, Daskalakis, and
  Rakhlin]{chen2026highaccuracy}
Fan Chen, Sinho Chewi, Constantinos Daskalakis, and Alexander Rakhlin.
\newblock High-accuracy sampling for diffusion models and log-concave
  distributions.
\newblock \emph{arXiv preprint arXiv:2602.01338}, 2026.

\bibitem[Chen et~al.(2023)Chen, Chewi, Li, Li, Salim, and
  Zhang]{chen2023sampling}
Sitan Chen, Sinho Chewi, Jerry Li, Yuanzhi Li, Adil Salim, and Anru~R. Zhang.
\newblock Sampling is as easy as learning the score: Theory for diffusion
  models with minimal data assumptions.
\newblock In \emph{International Conference on Learning Representations}, 2023.

\bibitem[Chi et~al.(2023)Chi, Feng, Du, Xu, Cousineau, Burchfiel, Tedrake, and
  Song]{chi2023diffusion}
Cheng Chi, Siyuan Feng, Yilun Du, Zhenjia Xu, Eric Cousineau, Benjamin
  Burchfiel, Russ Tedrake, and Shuran Song.
\newblock Diffusion policy: Visuomotor policy learning via action diffusion.
\newblock In \emph{Proceedings of Robotics: Science and Systems}, 2023.

\bibitem[De~Bortoli(2022)]{debortoli2022convergence}
Valentin De~Bortoli.
\newblock Convergence of denoising diffusion models under the manifold
  hypothesis.
\newblock \emph{Transactions on Machine Learning Research}, 2022.

\bibitem[Dembo and Zeitouni(2010)]{dembo2010large}
Amir Dembo and Ofer Zeitouni.
\newblock \emph{Large Deviations Techniques and Applications}, volume~38 of
  \emph{Stochastic Modelling and Applied Probability}.
\newblock Springer, 2nd edition, 2010.

\bibitem[Diepeveen et~al.(2025)Diepeveen, Batzolis, Shumaylov, and
  Sch{\"o}nlieb]{diepeveen2025pullback}
Willem Diepeveen, Georgios Batzolis, Zakhar Shumaylov, and Carola-Bibiane
  Sch{\"o}nlieb.
\newblock Score-based pullback {R}iemannian geometry: Extracting the data
  manifold geometry using anisotropic flows.
\newblock In \emph{Proceedings of the 42nd International Conference on Machine
  Learning}, volume 267, pages 13746--13773, 2025.

\bibitem[Edelsbrunner and M{\"u}cke(1994)]{edelsbrunner1994alpha}
Herbert Edelsbrunner and Ernst~P. M{\"u}cke.
\newblock Three-dimensional alpha shapes.
\newblock \emph{ACM Transactions on Graphics}, 13\penalty0 (1):\penalty0
  43--72, 1994.

\bibitem[Efron(2011)]{efron2011tweedie}
Bradley Efron.
\newblock Tweedie's formula and selection bias.
\newblock \emph{Journal of the American Statistical Association}, 106\penalty0
  (496):\penalty0 1602--1614, 2011.

\bibitem[Federer(1959)]{federer1959curvature}
Herbert Federer.
\newblock Curvature measures.
\newblock \emph{Transactions of the American Mathematical Society}, 93\penalty0
  (3):\penalty0 418--491, 1959.

\bibitem[Gouwens et~al.(2019)Gouwens, Sorensen, Berg, et~al.]{gouwens2019allen}
Nathan~W. Gouwens, Staci~A. Sorensen, Jim Berg, et~al.
\newblock Classification of electrophysiological and morphological neuron types
  in the mouse visual cortex.
\newblock \emph{Nature Neuroscience}, 22\penalty0 (7):\penalty0 1182--1195,
  2019.

\bibitem[Ho et~al.(2020)Ho, Jain, and Abbeel]{ho2020ddpm}
Jonathan Ho, Ajay Jain, and Pieter Abbeel.
\newblock Denoising diffusion probabilistic models.
\newblock In \emph{Advances in Neural Information Processing Systems},
  volume~33, pages 6840--6851, 2020.

\bibitem[Hutchinson(1989)]{hutchinson1989stochastic}
Michael~F. Hutchinson.
\newblock A stochastic estimator of the trace of the influence matrix for
  {L}aplacian smoothing splines.
\newblock \emph{Communications in Statistics--Simulation and Computation},
  18\penalty0 (3):\penalty0 1059--1076, 1989.

\bibitem[Jia et~al.(2024)Jia, Blessing, Jiang, Reuss, Donat, Lioutikov, and
  Neumann]{jia2024d3il}
Xiaogang Jia, Denis Blessing, Xinkai Jiang, Moritz Reuss, Atalay Donat, Rudolf
  Lioutikov, and Gerhard Neumann.
\newblock Towards diverse behaviors: A benchmark for imitation learning with
  human demonstrations.
\newblock In \emph{International Conference on Learning Representations}, 2024.

\bibitem[Kadkhodaie et~al.(2024)Kadkhodaie, Guth, Simoncelli, and
  Mallat]{kadkhodaie2024generalization}
Zahra Kadkhodaie, Florentin Guth, Eero~P. Simoncelli, and St{\'e}phane Mallat.
\newblock Generalization in diffusion models arises from geometry-adaptive
  harmonic representations.
\newblock In \emph{International Conference on Learning Representations}, 2024.

\bibitem[Karras et~al.(2022)Karras, Aittala, Aila, and Laine]{karras2022edm}
Tero Karras, Miika Aittala, Timo Aila, and Samuli Laine.
\newblock Elucidating the design space of diffusion-based generative models.
\newblock In \emph{Advances in Neural Information Processing Systems},
  volume~35, pages 26565--26577, 2022.

\bibitem[Kharitenko et~al.(2026)Kharitenko, Shen, De~Santi, He, and
  D{\"o}rfler]{kharitenko2026landing}
Andrey Kharitenko, Zebang Shen, Riccardo De~Santi, Niao He, and Florian
  D{\"o}rfler.
\newblock Landing with the score: {R}iemannian optimization through denoising.
\newblock In \emph{International Conference on Learning Representations}, 2026.

\bibitem[Koch et~al.(2019)Koch, Matveev, Jiang, Williams, Artemov, Burnaev,
  Alexa, Zorin, and Panozzo]{koch2019abc}
Sebastian Koch, Albert Matveev, Zhongshi Jiang, Francis Williams, Alexey
  Artemov, Evgeny Burnaev, Marc Alexa, Denis Zorin, and Daniele Panozzo.
\newblock {ABC}: A big {CAD} model dataset for geometric deep learning.
\newblock In \emph{Proceedings of the IEEE/CVF Conference on Computer Vision
  and Pattern Recognition}, pages 9601--9611, 2019.

\bibitem[Li et~al.(2026)Li, Shen, Hsieh, and He]{li2026geometry}
Xiang Li, Zebang Shen, Ya-Ping Hsieh, and Niao He.
\newblock When scores learn geometry: Rate separations under the manifold
  hypothesis.
\newblock In \emph{International Conference on Learning Representations}, 2026.

\bibitem[Lipman et~al.(2023)Lipman, Chen, Ben-Hamu, Nickel, and
  Le]{lipman2023flow}
Yaron Lipman, Ricky T.~Q. Chen, Heli Ben-Hamu, Maximilian Nickel, and Matt Le.
\newblock Flow matching for generative modeling.
\newblock In \emph{International Conference on Learning Representations}, 2023.

\bibitem[Liu et~al.(2023)Liu, Gong, and Liu]{liu2023rectified}
Xingchao Liu, Chengyue Gong, and Qiang Liu.
\newblock Flow straight and fast: Learning to generate and transfer data with
  rectified flow.
\newblock In \emph{International Conference on Learning Representations}, 2023.

\bibitem[Lu et~al.(2022)Lu, Zhou, Bao, Chen, Li, and Zhu]{lu2022dpm}
Cheng Lu, Yuhao Zhou, Fan Bao, Jianfei Chen, Chongxuan Li, and Jun Zhu.
\newblock {DPM-Solver}: A fast {ODE} solver for diffusion probabilistic model
  sampling in around 10 steps.
\newblock In \emph{Advances in Neural Information Processing Systems},
  volume~35, pages 5775--5787, 2022.

\bibitem[Pidstrigach(2022)]{pidstrigach2022score}
Jakiw Pidstrigach.
\newblock Score-based generative models detect manifolds.
\newblock In \emph{Advances in Neural Information Processing Systems},
  volume~35, pages 35852--35865, 2022.

\bibitem[Sakamoto et~al.(2024)Sakamoto, Sakamoto, Tanabe, Akagawa, Hayashi,
  Yaguchi, Suzuki, and Matsuo]{sakamoto2024tubular}
Kotaro Sakamoto, Ryosuke Sakamoto, Masato Tanabe, Masatomo Akagawa, Yusuke
  Hayashi, Manato Yaguchi, Masahiro Suzuki, and Yutaka Matsuo.
\newblock The geometry of diffusion models: Tubular neighbourhoods and
  singularities.
\newblock In \emph{Proceedings of the Geometry-grounded Representation Learning
  and Generative Modeling Workshop}, volume 251, pages 332--363, 2024.

\bibitem[Song et~al.(2021{\natexlab{a}})Song, Meng, and Ermon]{song2021ddim}
Jiaming Song, Chenlin Meng, and Stefano Ermon.
\newblock Denoising diffusion implicit models.
\newblock In \emph{International Conference on Learning Representations},
  2021{\natexlab{a}}.

\bibitem[Song et~al.(2021{\natexlab{b}})Song, Sohl-Dickstein, Kingma, Kumar,
  Ermon, and Poole]{song2021sde}
Yang Song, Jascha Sohl-Dickstein, Diederik~P. Kingma, Abhishek Kumar, Stefano
  Ermon, and Ben Poole.
\newblock Score-based generative modeling through stochastic differential
  equations.
\newblock In \emph{International Conference on Learning Representations},
  2021{\natexlab{b}}.

\bibitem[Sta{\'n}czuk et~al.(2024)Sta{\'n}czuk, Batzolis, Deveney, and
  Sch{\"o}nlieb]{stanczuk2024dimension}
Jan~Pawe{\l} Sta{\'n}czuk, Georgios Batzolis, Teo Deveney, and Carola-Bibiane
  Sch{\"o}nlieb.
\newblock Diffusion models encode the intrinsic dimension of data manifolds.
\newblock In \emph{Proceedings of the 41st International Conference on Machine
  Learning}, volume 235, pages 46412--46440, 2024.

\bibitem[Stein(1981)]{stein1981estimation}
Charles~M. Stein.
\newblock Estimation of the mean of a multivariate normal distribution.
\newblock \emph{The Annals of Statistics}, 9\penalty0 (6):\penalty0 1135--1151,
  1981.

\bibitem[Ventura et~al.(2025)Ventura, Achilli, Silvestri, Lucibello, and
  Ambrogioni]{ventura2025geometric}
Enrico Ventura, Beatrice Achilli, Gianluigi Silvestri, Carlo Lucibello, and
  Luca Ambrogioni.
\newblock Manifolds, random matrices and spectral gaps: The geometric phases of
  generative diffusion.
\newblock In \emph{International Conference on Learning Representations}, 2025.

\bibitem[Vincent(2011)]{vincent2011connection}
Pascal Vincent.
\newblock A connection between score matching and denoising autoencoders.
\newblock \emph{Neural Computation}, 23\penalty0 (7):\penalty0 1661--1674,
  2011.

\bibitem[Zhao et~al.(2026)Zhao, Xu, Shi, Chen, and Ni]{zhao2026weighted}
Ziqi Zhao, Run Xu, Chuanzheng Shi, Yu~Chen, and Qingjian Ni.
\newblock Recovering weighted tangent geometry from a single-scale score field.
\newblock \emph{arXiv preprint arXiv:2608.22334}, 2026.

\bibitem[Zhou and Jacobson(2016)]{zhou2016thingi10k}
Qingnan Zhou and Alec Jacobson.
\newblock {Thingi10K}: A dataset of 10,000 3{D}-printing models.
\newblock \emph{arXiv preprint arXiv:1605.04797}, 2016.

\end{thebibliography}

\clearpage
\phantomsection
\appendix
\raggedbottom
\numberwithin{table}{section}
\numberwithin{figure}{section}

\section*{Notation at a Glance}
\begin{center}
\footnotesize
\renewcommand{\arraystretch}{1.15}
\setlength{\tabcolsep}{3pt}
\begin{tabular}{@{}>{\raggedright\arraybackslash}p{0.26\linewidth} >{\raggedright\arraybackslash}p{0.49\linewidth} >{\raggedright\arraybackslash}p{\dimexpr0.25\linewidth-4\tabcolsep\relax}@{}}
\toprule
Notation & Meaning & Location \\
\midrule
$X \sim \mu,\ M = \supp\mu,\ d,\ D$ & Clean data, compact support in $\R^D$, intrinsic and ambient dimensions & Sec.~\ref{sec:setup}, Thm.~\ref{thm:regimes} \\
$Z,\ \xi \sim \mathcal{N}(0, I_D),\ \phi_s$ & Standard Gaussian noise/probes and isotropic density $\mathcal{N}(0, s^2 I_D)$ & Secs.~\ref{sec:setup}, \ref{sec:stein} \\
$X_t,\ v_t,\ s,\ s_{\min}$ & Flow-matching interpolant, velocity field, noise scale $(1-t)/t$, and floor & Secs.~\ref{sec:setup}, \ref{sec:exp} \\
$Y_s = X + sZ,\ P_s,\ p_s$ & Rescaled noisy state, marginal law, and density & Sec.~\ref{sec:setup} \\
$\pi_s^y,\ u_s,\ D_s$ & Data posterior, scaled score $s\nabla\log p_s$, and conditional mean & Eq.~\eqref{eq:tweedie} \\
$\mathsf{A}_s,\ V_s,\ T_s$ & $s^{-2}\cov_{\pi_s^y}(X) = \nabla D_s$, total posterior variance, and trace $\tr\mathsf{A}_s$ & Eq.~\eqref{eq:jac-cov}, Thms.~\ref{thm:density}--\ref{thm:stein} \\
$a = r/s,\ b = (s-r)/r,\ F_a$ & Noise-scale ratio, relative step size, and one-step update & Eq.~\eqref{eq:jump}, Thm.~\ref{thm:density} \\
$R_{s\to r},\ q_{s\to r},\ Q_s$ & Pushforward $(F_a)_\# P_s$, pushforward density, and terminal law & Sec.~\ref{sec:setup}, Thms.~\ref{thm:ldp}, \ref{thm:density} \\
$\Pi_M(y),\ d(y, M)$ & Metric projection onto $M$ and Euclidean distance to $M$ & Thm.~\ref{thm:ldp} \\
$I_{M,a},\ \Delta I_{M,a},\ V_0$ & One-step LDP rate function, amplification gap, and projection variance & Thm.~\ref{thm:ldp} \\
$\eta,\ \tau = \sqrt{s^2+\eta^2},\ \mathcal{C}_{s,\eta},\ \mathcal{C}_\tau$ & Perturbation scale, convolved scale, Stein distance bound, and Self-Stein form & Eqs.~\eqref{eq:stein-cert}, \eqref{eq:self-stein} \\
$\mathcal{D}_\tau,\ \mathcal{S}_\tau$ & Displacement score $\E_\xi\|D_\tau(z+\tau\xi)-z\|^2$ and Stein term $\E_\xi V_\tau$ & Prop.~\ref{prop:stein-nec} \\
$\widetilde{D}_\tau,\ e_\eta(y),\ \widehat{\mathcal{C}}_\tau,\ \widehat{\mathcal{D}}_\tau$ & Approximate denoiser, local probe RMS error, and empirical $\mathcal{C}_\tau$/$\mathcal{D}_\tau$ scores & Thm.~\ref{thm:stein}, Alg.~\ref{alg:stein}, App.~\ref{app:exp} \\
$K_{\mathrm{mc}},\ K,\ H$ & Antithetic pairs, step/candidate count, and diameter bound & Prop.~\ref{prop:twopoint}, Sec.~\ref{sec:stein} \\
\bottomrule
\end{tabular}
\end{center}

\section{Proofs of Theorem~\ref{thm:ldp} and Proposition~\ref{prop:twopoint}}
\label{app:thm1}

\paragraph{Proof roadmap for Theorem~\ref{thm:ldp}.}
We introduce the convex log-partition potential $\Psi_s$ whose limit $\Psi_0$ captures the squared distance to $M$.
Closedness of the subdifferential graph and exponential tightness yield the LDP upper bound, a strictly convex tilting argument gives the lower bound, and conjugate duality provides a unique representation for $0 < a < 1$.
For $a = 0$ and finite $M$ in general position, the sublevel sets recover the geometric realization of the alpha complex. For $0 < a < 1$, global invertibility from Theorem~\ref{thm:density} yields the locally uniform density-ratio limit.

\begin{proof}[Proof of Theorem~\ref{thm:ldp}]
\emph{Part 1 (Unified empty-ball LDP).}
\textbf{Potential and log-density limit.}
Fix $R > 0$ with $M \subset B(0, R)$. Define $f_y(x) := \langle y, x\rangle - \|x\|^2/2$ and
\begin{equation*}
  \Psi_s(y) := s^2 \log \int_M e^{f_y(x)/s^2}\,\dd\mu(x), \qquad
  \Psi_0(y) := \max_{x\in M} f_y(x) = \tfrac{1}{2}\bigl(\|y\|^2 - d(y, M)^2\bigr).
\end{equation*}
The posterior $\pi_s^y$ has density proportional to $e^{f_y(x)/s^2}$ with respect to $\mu$.
By compactness of $M$, differentiating under the integral yields $\nabla\Psi_s = D_s$ and $\nabla D_s(y) = \mathsf{A}_s(y) = s^{-2}\cov_{\pi_s^y}(X) \succeq 0$.
Since $D_s(y) \in \conv M$, every $x \in M$ obeys $\|x - D_s(y)\| \le \diam(M)$, hence
\begin{equation}
  \|\nabla D_s(y)\|_{\mathrm{op}} \le \tr\mathsf{A}_s(y) = T_s(y) = s^{-2} V_s(y) \le s^{-2}\diam(M)^2.
  \label{eq:app-lip}
\end{equation}
For any $\eps > 0$, a small ball $B$ around a maximizer of $f_y$ satisfies $f_y \ge \Psi_0(y) - \eps$ on $B \cap M$ and $\mu(B) > 0$, so $\Psi_0(y) - \eps + s^2\log\mu(B) \le \Psi_s(y) \le \Psi_0(y)$.
Letting $s \downarrow 0$ and then $\eps \downarrow 0$ gives pointwise convergence.
Both potentials are $R$-Lipschitz since $M \subset B(0, R)$, so a finite net yields locally uniform convergence.
Completing the square gives, locally uniformly in $y$,
\begin{equation}
  s^2 \log p_s(y) = \Psi_s(y) - \tfrac{1}{2}\|y\|^2 - \tfrac{D}{2}s^2\log(2\pi s^2) \longrightarrow -\tfrac{1}{2} d(y, M)^2.
  \label{eq:app-logp}
\end{equation}

\textbf{Subdifferential and closedness.}
Every nearest point $x \in \Pi_M(y)$ belongs to $\partial\Psi_0(y)$.
Conversely, for any direction $v$ and $x_h \in \Pi_M(y + hv)$ ($h > 0$),
\begin{equation*}
  \max_{x\in\Pi_M(y)} \langle v, x\rangle \le \frac{\Psi_0(y+hv) - \Psi_0(y)}{h} \le \langle v, x_h\rangle.
\end{equation*}
All cluster points of $x_h$ as $h \downarrow 0$ lie in $\Pi_M(y)$, so hyperplane separation gives $\partial\Psi_0(y) = \conv\Pi_M(y)$.
If $y_s \to y$ and $D_s(y_s) \to m$, passing to the limit in $\Psi_s(u) \ge \Psi_s(y_s) + \langle D_s(y_s), u - y_s\rangle$ shows $m \in \partial\Psi_0(y)$, proving closedness of the subdifferential graph $\operatorname{gph}\partial\Psi_0$.
Restricting to $d(y, M)^2 \le 2\lambda$ yields a compact set of pairs $(y, m)$, so the infimum defining $I_{M,a}(w)$ is attained whenever finite and $\{I_{M,a} \le \lambda\}$ is compact. Hence $I_{M,a}$ is a good rate function.

\textbf{LDP upper bound.}
The bounds $d(Y_s, M) \le s\|Z\|$ and $\|F_a(Y_s)\| \le R + s\|Z\|$ yield exponential tightness. Indeed, Markov's inequality applied to $e^{\theta\|Z\|^2}$ ($\theta \uparrow 1/2$) gives $\limsup_{s\downarrow 0} s^2\log\Pr(s\|Z\| > \rho) \le -\rho^2/2$ for every $\rho > 0$.
For closed $F$ and $0 < \rho^2/2 < \inf_F I_{M,a}$, the image of $\{y : d(y, M) \le \rho\}$ under $F_a$ misses $F$ for all sufficiently small $s$. Otherwise, compactness produces a cluster point $(y, m)$ on $\operatorname{gph}\partial\Psi_0$ with $a y + (1-a)m \in F$ and rate at most $\rho^2/2$.
Hence $R_{s\to as}(F) \le \Pr(s\|Z\| > \rho)$, and optimizing over $\rho$ gives $\limsup_{s\downarrow 0} s^2\log R_{s\to as}(F) \le -\inf_F I_{M,a}$.

\textbf{LDP lower bound.}
Fix an open set $G$ and any $w = ay + (1-a)m \in G$ with $m \in \partial\Psi_0(y)$.
To construct a recovery sequence $y_s \to y$ with $D_s(y_s) \to m$, define
\begin{equation*}
  y_s := \arg\min_u \Bigl\{\Psi_s(u) - \langle m, u\rangle + \tfrac{1}{2}\|u - y\|^2\Bigr\}.
\end{equation*}
The objective is $1$-strongly convex and coercive, and its optimality condition $y_s - y = m - D_s(y_s)$ bounds $y_s$.
Local uniform convergence to the $1$-strongly convex limit $\Psi_0(u) - \langle m, u\rangle + \frac{1}{2}\|u - y\|^2$ (uniquely minimized at $y$) forces $y_s \to y$, $D_s(y_s) \to m$, and $F_a(y_s) \to w$.
Choose $\delta > 0$ with $B(w, \delta) \subset G$.
By~\eqref{eq:app-lip}, $F_a$ is $(1 + \diam(M)^2)/s^2$-Lipschitz for $s \le 1$, so for $c_\delta = \delta / [2(1 + \diam(M)^2)]$ and small $s$, the ball $B_s = B(y_s, c_\delta s^2)$ maps entirely into $G$.
With $\omega_D$ denoting the unit-ball volume,
\begin{equation*}
  s^2\log R_{s\to as}(G) \ge s^2\log\bigl[\omega_D(c_\delta s^2)^D\bigr] + \inf_{u\in B_s} s^2\log p_s(u) \longrightarrow -\tfrac{1}{2} d(y, M)^2
\end{equation*}
by~\eqref{eq:app-logp}. Optimizing over $(y, m)$ yields $\liminf_{s\downarrow 0} s^2\log R_{s\to as}(G) \ge -\inf_G I_{M,a}$.

\textbf{Unique representation for $0 < a < 1$.}
Define $\Psi_{0,a}(y) := \frac{a}{2}\|y\|^2 + (1-a)\Psi_0(y)$.
The tilted objective $\Psi_{0,a} - \langle w, \cdot\rangle$ is $a$-strongly convex and coercive, so its unique minimizer $y$ satisfies $w \in \partial\Psi_{0,a}(y) = a y + (1-a)\partial\Psi_0(y)$. In terms of the convex conjugate $\Psi_{0,a}^*$, this yields $y = \nabla\Psi_{0,a}^*(w)$ and $m = (w - ay)/(1-a)$.

\emph{Part 2 (Terminal support and alpha complex).}
Set $C := \conv M$ and $E := \operatorname{span}(C - C)$.
Because $\pi_s^y$ is equivalent to $\mu$, its mean $D_s(y)$ cannot lie on a proper supporting hyperplane of $C$ inside $\operatorname{aff} C$, so $D_s(\R^D) \subseteq \relint C$.
Conversely, for any $w \in \relint C$, consider $\Psi_s(u) - \langle w, u\rangle$ on $E$.
If a sublevel set were unbounded with $\|u\| \to \infty$ and $u/\|u\| \to v \in E$ ($\|v\| = 1$), the condition $w \in \relint C$ ensures $\max_{x\in M} \langle v, x - w\rangle > 0$.
Thus a fixed small ball $B$ around a maximizer satisfies $\mu(B) > 0$ and $\langle u, x - w\rangle \ge \eps\|u\|$ on $B \cap M$, giving $\Psi_s(u) - \langle w, u\rangle \ge \eps\|u\| - R^2/2 + s^2\log\mu(B) \to +\infty$, a contradiction.
At a minimizer, $D_s(u) - w$ lies in both $E$ (since $D_s(u), w \in C$) and $E^\perp$, so $D_s(u) = w$.
Continuity of $D_s$ and positivity of $p_s$ yield $\supp Q_s = \overline{D_s(\R^D)} = C$.

Attainment in Part~1 gives $\{w : I_M(w) \le \lambda\} = \bigcup_{d(y,M)\le\sqrt{2\lambda}} \conv\Pi_M(y)$.
For finite $M$, the alpha complex at radius $\rho$ is the nerve of the closed restricted Voronoi cells $\{y : x \in \Pi_M(y),\ \|y-x\| \le \rho\}$ for $x \in M$. A subset $\sigma \subseteq M$ lies in the nerve if and only if $\sigma \subseteq \Pi_M(y)$ for some $y$ with $d(y, M) \le \rho$.
In general position, taking convex hulls recovers the geometric realization at $\rho = \sqrt{2\lambda}$.

When $s^2\log N(s) \to \lambda \in (0, \infty)$, Part~1 gives $\liminf s^2\log[N(s)Q_s(G)] \ge \lambda - I_M(w) > 0$ for any open neighborhood $G$ of $w$ with $I_M(w) < \lambda$, so $(1 - Q_s(G))^{N(s)} \le e^{-N(s)Q_s(G)} \to 0$.
For closed $F$ with $\inf_F I_M > \lambda$, the union bound $N(s)Q_s(F)$ has upper logarithmic rate at most $\lambda - \inf_F I_M < 0$.
For two points separated by $\Delta$, every interior point of the segment requires both endpoints in $\Pi_M(y)$ and hence a ball radius of at least $\Delta/2$, attained at the midpoint. This yields constant rate $\Delta^2/8$ and critical scale $s_{\mathrm{crit}} \sim \Delta/(2\sqrt{2\log N})$.

\emph{Part 3 (Intermediate-step density amplification).}
Substituting $as$ into~\eqref{eq:app-logp} and dividing by $a^2$ yields $s^2\log p_{as}(w) \to -d(w, M)^2/(2a^2)$ locally uniformly.
Writing $m = \sum_i \alpha_i x_i$ with $x_i \in \Pi_M(y)$ gives $d(y, M)^2 = \|y - m\|^2 + \sum_i \alpha_i \|x_i - m\|^2$, so $V_0(y, m) \ge 0$ with equality if and only if $m \in \Pi_M(y)$.
For every $x \in M$,
\begin{align*}
  \|w - x\|^2 &= a\|y - x\|^2 + (1-a)\|m - x\|^2 - a(1-a)\|y - m\|^2 \\
  &\ge a^2 d(y, M)^2 + a(1-a)V_0(y, m) + (1-a)d(m, M)^2.
\end{align*}
Minimizing over $x$, dividing by $2a^2$, and subtracting $I_{M,a}(w) = d(y, M)^2/2$ yields the stated inequality.
If $V_0(y, m) = 0$, taking $x = m$ forces $d(w, M) \le a\,d(y, M)$ and thus $\Delta I_{M,a}(w) = 0$.

By Theorem~\ref{thm:density}, whose diffeomorphism proof uses only~\eqref{eq:jac-cov}, $F_a$ is a global $C^\infty$ diffeomorphism.
Write $y_s := F_a^{-1}(w)$ and $\Psi_{s,a}(u) := \frac{a}{2}\|u\|^2 + (1-a)\Psi_s(u)$.
Since $y_s$ minimizes $\Psi_{s,a} - \langle w, \cdot\rangle$, both $\|y_s\|$ and $\|y\|$ are uniformly bounded on compact sets of $w$, and strong convexity of $\Psi_{0,a}$ with $\Psi_s \le \Psi_0$ gives
\begin{equation*}
  \tfrac{a}{2}\|y_s - y\|^2 \le \Psi_{0,a}(y_s) - \Psi_{0,a}(y) - \langle w, y_s - y\rangle \le (1-a)\bigl(\Psi_0(y_s) - \Psi_s(y_s)\bigr) \longrightarrow 0
\end{equation*}
uniformly on compact sets.
Thus $s^2\log p_s(y_s) = -I_{M,a}(w) + o(1)$.
By~\eqref{eq:app-lip}, the Jacobian determinant satisfies
\begin{equation*}
  a^D \le \det\nabla F_a(y_s) = \det\bigl(a I_D + (1-a)\mathsf{A}_s(y_s)\bigr) \le \bigl(a + (1-a)\diam(M)^2/s^2\bigr)^D,
\end{equation*}
so $s^2\log\det\nabla F_a(y_s) = o(1)$ uniformly.
Change of variables gives
\begin{equation*}
  s^2\log q_{s\to as}(w) = s^2\log p_s(y_s) - s^2\log\det\nabla F_a(y_s) = -I_{M,a}(w) + o(1)
\end{equation*}
locally uniformly. Subtracting the limit of $s^2\log p_{as}(w)$ completes the proof.
\end{proof}

\begin{proof}[Proof of Proposition~\ref{prop:twopoint}]
\emph{Part 1 (Two modes, arbitrary $K$ steps).}
The posterior odds of $c$ versus $-c$ are $e^{2cy/s^2}$, so $D_s(y) = c\tanh(cy/s^2)$ and $|D_s(y)| < c/2 \iff |y| < s^2\ell/c$, where $\ell := \operatorname{arctanh}(1/2) = \frac{1}{2}\log 3$.
Conditioning on $X = c$ by symmetry yields $-g - \ell/g < Z < -g + \ell/g$, proving the exact formula and $P_{\mathrm{exact}} \sim \frac{2}{\sqrt{6\pi}\,g} e^{-g^2/2}$ via $z = -g + u/g$.

Under $x_{k+1} = x_k + (t_{k+1} - t_k)v_{t_k}(x_k)$, the opening step uses $v_0(Z) = \E[X] - Z = -Z$, giving $x_1 = (1 - t_1)Z$ and rescaled iterate $y_1 = x_1/t_1 = s_1 Z$.
For $1 \le k \le K-2$, the FM identity $v_t(ty) = (D_s(y) - ty)/(1-t)$ gives $y_{k+1} = y_k + (1 - s_{k+1}/s_k)(D_{s_k}(y_k) - y_k)$.
Setting $g_k := c/s_k$ ($g_0 = 0$, $g_{K-1} = g$), $\Delta_k := g_{k+1} - g_k > 0$, and $z_k := y_k/s_k$ simplifies this recursion to $z_1 = Z$ and $z_{k+1} = z_k + \Delta_k \tanh(g_k z_k)$, with terminal step $x_K = D_s(y_{K-1})$.
Since $|\tanh u| \le |u|$, induction gives $|z_{K-1}| \le B|Z|$ where $B = \prod_{k=1}^{K-2}(1 + g_k\Delta_k) = \prod_{k=1}^{K-2}\bigl(1 + \frac{c^2(s_k - s_{k+1})}{s_k^2 s_{k+1}}\bigr)$.
Thus $P_{K\text{-Euler}} = \Pr(|z_{K-1}| < \ell/g) \ge 2\Phi(\ell/(gB)) - 1$, with exact equality at $K = 2$.
With $n = K - 2 \ge 1$ and $\Delta_0 = g_1$, Cauchy--Schwarz gives $2\sum_{k=1}^n g_k\Delta_k = g^2 - \sum_{k=0}^n \Delta_k^2 \le \frac{n}{n+1}g^2$, and AM--GM yields $B \le \bigl(1 + \frac{g^2}{2(K-1)}\bigr)^{K-2}$.

To show tightness, let $u_* > 0$ satisfy $z_{K-1}(u_*) = \ell/g$ (so $P_{K\text{-Euler}} = 2\Phi(u_*) - 1$).
For $z_k > 0$, convexity of $\sinh$ and concavity of $\tanh$ on $[0, \infty)$ imply $\sinh(gz_{k+1})/\sinh(gz_k) \ge 1 + g\Delta_k \tanh(g_k z_k)/\tanh(gz_k) \ge 1 + g_k\Delta_k$. Iterating over $k$ gives $\sinh\ell \ge B\sinh(gu_*) \ge Bgu_*$, so $\ell/(gB) \le u_* \le \sinh\ell/(gB)$ and $-\log P_{K\text{-Euler}} = \log g + \log B + O(1)$ uniformly in the schedule.
Since $g^{-2}\log B \le \frac{n}{g^2}\log\bigl(1 + \frac{g^2}{2(n+1)}\bigr)$, any positive exponential rate on the $g^2$ scale requires $K = \Omega(g^2)$. Achieving rate $1/2$ requires $K/g^2 \to \infty$, and the schedule $g_k = kg/(n+1)$ attains this rate.

\emph{Part 2 (General support, two steps).}
Independence gives $v_0(Z) = \bar x - Z$, so $y_1 = \bar x + sZ$ and $Q_s^{\mathrm{2E}} = (D_s)_\#\mathcal{N}(\bar x, s^2 I_D)$.
Fix $R > 0$ with $p := \mu(B(0, R)) > 0$, and write $\mathcal{Z}_s(y) = \int e^{-\|x-y\|^2/(2s^2)}\,\dd\mu(x)$.
Applying Jensen's inequality to $x \mapsto \exp(\|x-y\|^2/(2s^2))$ under $\pi_s^y$ yields $\E_{\pi_s^y}\|X - y\|^2 \le -2s^2\log\mathcal{Z}_s(y) \le (\|y\| + R)^2 + 2s^2\log(1/p)$. Consequently, $D_s$ is locally uniformly bounded for $s \le 1$, and $\nabla D_s = s^{-2}\cov_{\pi_s^y}(X)$ gives $D_s$ a local $O(s^{-2})$ Lipschitz constant.
Hence the convex-potential proof of Theorem~\ref{thm:ldp}(1) carries over with input log-density rate $J(y) = \|y - \bar x\|^2/2$ in place of $d(y, M)^2/2$. Closedness of $\operatorname{gph}\partial\Psi_0$, compactness of $\{J \le \lambda\}$, and local boundedness of $D_s$ yield a good rate function, exponential tightness, and the LDP upper bound. For the lower bound, consider the recovery sequence $y_s = \arg\min_u\{\Psi_s(u) - \langle w, u\rangle + \frac{1}{2}\|u-y\|^2\}$, whose defining objective is $1$-strongly convex. Convexity of $\Psi_s$, namely $\Psi_s(y_s) - \Psi_s(y) \ge \langle D_s(y), y_s - y\rangle$, implies $\|y_s - y\| \le 2\|w - D_s(y)\|$, which remains uniformly bounded as $s \downarrow 0$. Evaluating on the ball $B(y_s, \delta s^2)$ then completes the argument.
Since the infimum is attained whenever finite and $J(y) = 0 \iff y = \bar x$, $\{I_M^{\mathrm{2E}} = 0\} = \conv\Pi_M(\bar x)$.
\end{proof}

\section{Proof of Theorem~\ref{thm:regimes}}
\label{app:thm2}

\begin{proof}[Proof of Theorem~\ref{thm:regimes}]
\emph{Part 1 (Smooth single branch).}
By compactness, there exist common radii $\rho, \rho' > 0$ such that around every $p \in M$ a patch $x(u) = p + u + g(u)$ for $\|u\| < \rho$, with normal-valued $g$, $g(0) = Dg(0) = 0$, $D^2 g(0) = \mathrm{II}_p$, and uniformly bounded $C^3$ norm, covers $M \cap B(p, \rho')$.
Shrink $\rho$ so $\|Dg\| \le 1$. Projecting $D^2 g(u)[v, v] \in N_p M$ onto $N_{x(u)} M$ (where it equals $\mathrm{II}_{x(u)}(v + Dg(u)v, v + Dg(u)v)$) and using $\|Dg\| \le 1$ bounds $\|D^2 g(u)[v, v]\| \le 2^{3/2}\kappa\|v\|^2$ and $\|g(u)\| \le C\kappa\|u\|^2$.
Setting $B_n := (I - S_n)^{-1}$ and factoring out the Gaussian weight at $p$ leaves $e^{-\psi(u)/s^2} \omega(u)\,\dd u$, where
\begin{align*}
  \psi(u) &= \tfrac{1}{2}\bigl(\|y - x(u)\|^2 - \|n\|^2\bigr) = \tfrac{1}{2}\langle u, B_n^{-1} u\rangle - \tfrac{1}{6}\langle n, D^3 g(0)[u, u, u]\rangle + o(\|u\|^3), \\
  \omega(u) &= f(x(u))\sqrt{\det(I + Dg(u)^\top Dg(u))} = f(p) + \langle\nabla_M f(p), u\rangle + o(\|u\|).
\end{align*}
Since $\|S_n\| \le c_0 < 1$, shrinking $\rho$ ensures $\psi(u) \asymp \|u\|^2$ uniformly.
Outside the patch, compactness and unique projection yield a strictly positive distance gap, so discarded mass is $O(e^{-c/s^2})$ while the local normalizer is $\asymp s^d$.

Setting $u = sv$ and letting $W \sim \mathcal{N}(0, B_n)$ on $T_p M$, the rescaled weight relative to $f(p)e^{-\langle v, B_n^{-1}v\rangle/2}$ expands as
\begin{equation*}
  1 + s\Bigl(\langle\nabla_M\log f(p), v\rangle + \tfrac{1}{6}\langle n, D^3 g(0)[v,v,v]\rangle\Bigr) + o(s),
\end{equation*}
whose deviation from $1$, multiplied by $e^{-\langle v, B_n^{-1}v\rangle/2}$ and divided by $s$, is dominated on $\{s\|v\| < \rho\}$ by $C(\|v\| + \|v\|^3)e^{-c'\|v\|^2}$ (after shrinking $\rho$ if needed).
Writing $P_T$ and $P_N$ for orthogonal projections onto $T_p M$ and $N_p M$, the odd linear term vanishes in the denominator, giving
\begin{align*}
  P_T(D_s(y) - p) &= s^2 B_n\nabla_M\log f(p) + \tfrac{s^2}{6}\E\bigl[W\langle n, D^3g(0)[W,W,W]\rangle\bigr] + o(s^2), \\
  P_N(D_s(y) - p) &= \tfrac{s^2}{2}\E\,\mathrm{II}_p(W, W) + o(s^2).
\end{align*}

Because tangential displacement is absorbed along the manifold to fourth order and $D_s(y) - p = O(s^2)$, any nearest point on $M$ lies within $O(s^2)$ of $p$ with normal coordinate $O(\kappa s^4)$.
Thus $|d(D_s(y), M) - \|P_N(D_s(y) - p)\|| \le C\kappa s^4$, and contracting $\mathrm{II}_p$ with $\E[WW^\top] = B_n$ proves the formula.
Sending $n \to 0$ gives $B_n \to I$ and $s^2 H_M(p)/2$.

\emph{Part 2 (Branching singularity).}
Put $\mu^{(s)} := s^{-d}\mu(x_* + s\,\cdot)$ and $M_s := (M - x_*)/s$.
Let $C_0, r_0 > 0$ satisfy $\mu(B(x_*, r)) \le C_0 r^d$ for all $r \le r_0$.
Replacing $C_0$ by $\max(C_0, r_0^{-d})$ extends $\mu^{(s)}(B(0, t)) \le C_0 t^d$ to all $t > 0$, and vague convergence passes this bound to $\nu$.
Summing over unit radial shells gives $(\phi_\sigma * \lambda)(z) \le C_2(1 + \|z\|)^d$ for $\lambda \in \{\mu^{(s)}, \nu\}$ and $\sigma \in \{1, \sqrt{2}\}$, allowing passage from compact cutoffs to full Gaussian integrals.
Defining $p_{\nu,s}(z) := s^{D-d} p_s(x_* + sz)$, $m_s(z) := (D_s(x_* + sz) - x_*)/s$, and $D_\nu(z) := p_\nu(z)^{-1}\!\int u\,\phi_1(z-u)\,\nu(\dd u)$, we obtain
\begin{align*}
  p_{\nu,s}(z) &= (\phi_1 * \mu^{(s)})(z) \to p_\nu(z), \qquad
  m_s(z) \to D_\nu(z), \\
  s^{-d} Q_s(x_* + sU) &= \int_{\R^D}\!\mathbf{1}\{m_s(z) \in U\} p_{\nu,s}(z)\,\dd z.
\end{align*}

To pass from local convergence to integrals over $\R^D$, we bound the tail via Jensen's inequality applied to $x \mapsto \exp(\|x - y\|^2/(4s^2))$, giving
\begin{equation*}
  p_s(y)\exp\!\left(\frac{\|D_s(y) - y\|^2}{4s^2}\right) \le \int e^{\|x-y\|^2/(4s^2)}\phi_s(y - x)\,\mu(\dd x) = 2^{D/2} p_{\sqrt{2}s}(y).
\end{equation*}
Choosing $A > 0$ with $U \subset B(0, A)$, on $\{m_s(z) \in U\}$ we have $\|m_s(z) - z\| \ge (\|z\| - A)_+$, so $\mathbf{1}\{m_s(z) \in U\} p_{\nu,s}(z) \le 2^{D/2} C_2 (1 + \|z\|)^d e^{-(\|z\| - A)_+^2 / 4}$, which is integrable.
Dominated convergence using the null-boundary assumption proves the limit.
Local Hausdorff convergence yields $d(x_* + su, M) = s\,d(u, M_s) = s(d(u, C) + o(1))$ uniformly on $U$, establishing distance $\Theta(s)$.

\emph{Part 3 (Separated modes).}
Since $\diam(M) \le (1 + 2C_0)\Delta$ and $D_s(y) \in \conv M$, hitting $G$ forces $c_1\Delta \le d(D_s(y), M) \le (1 + 2C_0)\Delta$.
For any $w \in \conv\Pi_M(y)$, picking a random variable $X'$ supported on $\Pi_M(y)$ with mean $w$ gives $d(y, M)^2 = \|y - w\|^2 + \E\|w - X'\|^2 \ge d(w, M)^2$, so $I_M(w) \ge d(w, M)^2/2$.
Together with $\inf_G I_M \le C_1\Delta^2$, Theorem~\ref{thm:ldp}(1) at $a = 0$ yields
\begin{equation*}
  -C_1\Delta^2 \le \liminf_{s\downarrow 0} s^2\log Q_s(G) \le \limsup_{s\downarrow 0} s^2\log Q_s(G) \le -\tfrac{1}{2}c_1^2\Delta^2.
\end{equation*}

For a closest pair $(x_1, x_2)$ with midpoint $v$, we have $\Pi_M(v) = \{x_1, x_2\}$ (by the strict triangle inequality, since $d(M_1, M_2) = \Delta$).
Every $y$ lies at distance $\ge \Delta/2$ from at least one component, so the joint event implies $\Pr(s\|Z\| \ge \Delta/2 \mid Y_s = y) \ge \min_i \pi_s^y(M_i) > \beta$, and Markov's inequality bounds its probability by $\beta^{-1}\Pr(s\|Z\| \ge \Delta/2)$, giving the upper rate $-\Delta^2/8$.
For the lower bound, the recovery sequence of Theorem~\ref{thm:ldp} for $(v, v)$ gives $y_s \to v$ and $D_s(y_s) \to v$.
Compactness forces every weak limit of $\pi_s^{y_s}$ onto $\{x_1, x_2\}$ with equal weights $1/2$ (since $D_s(y_s) \to v = (x_1 + x_2)/2$), so $\pi_s^{y_s}(M_i) \to 1/2$.
Differentiating the posterior mass yields
\begin{equation*}
  \nabla_y \pi_s^y(M_1) = s^{-2}\cov_{\pi_s^y}\bigl(\mathbf{1}_{M_1}(X), X\bigr),
\end{equation*}
hence $\|\nabla_y \pi_s^y(M_1)\| \le \diam(M)/s^2$.
Together with~\eqref{eq:app-lip}, a ball $B(y_s, c s^2/\Delta)$ stays inside the joint event for small $c > 0$. By~\eqref{eq:app-logp}, $s^2\log p_s \to -\Delta^2/8$ uniformly on this ball, whose volume contributes $o(1)$ on the $s^2\log$ scale.
\end{proof}

\section{Proofs of Theorems~\ref{thm:density} and~\ref{thm:stein}, Corollary~\ref{cor:self-stein}, and Proposition~\ref{prop:stein-nec}}
\label{app:thm3}

\begin{proof}[Proof of Theorem~\ref{thm:density}]
Let $\mu$ be any Borel probability measure on $\R^D$ and fix $s > 0$.
For $y$ in any compact set, every derivative of $\phi_s(y - x)$ multiplied by any polynomial in $x$ is dominated by $C(1 + \|x\|)^N e^{-\|x\|^2/(4s^2)}$, which is uniformly bounded and hence $\mu$-integrable.
Thus $p_s \in C^\infty(\R^D)$ is strictly positive, all polynomial moments of $\pi_s^y$ are finite, and differentiating under the integral gives $\nabla D_s(y) = \mathsf{A}_s(y) = s^{-2}\cov_{\pi_s^y}(X) \succeq 0$.
Consequently, $\nabla F_a(y) = a I_D + (1-a)\mathsf{A}_s(y) \succeq a I_D$ everywhere on $\R^D$.
Integrating along segments gives $\langle F_a(y) - F_a(x), y - x\rangle \ge a\|y - x\|^2$, hence $\|F_a(y) - F_a(x)\| \ge a\|y - x\|$ and $\|F_a(y)\| \ge a\|y\| - \|F_a(0)\| \to \infty$.
Therefore $F_a$ is a proper local $C^\infty$ diffeomorphism, hence a global $C^\infty$ diffeomorphism by Hadamard's theorem, with $a^{-1}$-Lipschitz inverse. This argument does not require compact support and is independent of Theorem~\ref{thm:ldp}(3).

Set $m := D_s(y)$ and $w := F_a(y)$, so $w - m = a(y - m)$ and $r = as$.
Because $\pi_s^y$ and $\pi_r^w$ are equivalent to $\mu$, $\log(\dd\pi_s^y/\dd\pi_r^w)(x) = D\log a + \log(p_r(w)/p_s(y)) + \|w - x\|^2/(2r^2) - \|y - x\|^2/(2s^2)$ is quadratic in $x$, hence $\pi_s^y$-integrable with finite $\KL(\pi_s^y\,\|\,\pi_r^w)$.
Taking expectations under $\pi_s^y$ and expanding around $m = \E_{\pi_s^y}[X]$ cancels the cross terms. Since $\|w - m\|^2/r^2 = \|y - m\|^2/s^2$ and $r^{-2} - s^{-2} = s^{-2}(2b + b^2)$, we obtain
\begin{equation*}
  \log\frac{p_s(y)}{p_r(w)} = D\log a + \Bigl(b + \frac{b^2}{2}\Bigr) T_s(y) - \KL(\pi_s^y \,\|\, \pi_r^w).
\end{equation*}
Since $\nabla F_a = a(I_D + b\mathsf{A}_s)$, change of variables gives $\log q_{s\to r}(w) = \log p_s(y) - D\log a - \log\det(I_D + b\mathsf{A}_s(y))$, proving the exact identity.
Applying $\log(1 + u) \ge u - u^2/2$ ($u \ge 0$) eigenvalue by eigenvalue cancels the linear term. Dropping $\KL \ge 0$ and using $\tr(\mathsf{A}_s^2) \le (\tr\mathsf{A}_s)^2$ gives the upper bounds.

\emph{Multi-step telescoping and exact KL decomposition.}
Write $h_{s,r}(y) := \log(q_{s\to r}(F_a(y))/p_r(F_a(y)))$. Given $s_0 > \dots > s_K > 0$ and $\nu_{s_0} \ll P_{s_0}$, set $a_k := s_k / s_{k-1}$, $w_k = F_{a_k}(w_{k-1})$ at source scale $s_{k-1}$, $\nu_{s_k} = (F_{a_k})_\#\nu_{s_{k-1}}$, and $\rho_k := \dd\nu_{s_k}/\dd P_{s_k}$. By change of variables, $\rho_k(w_k) = \rho_{k-1}(w_{k-1}) e^{h_{s_{k-1},s_k}(w_{k-1})}$, which telescopes along trajectories to $\log\rho_K(w_K) = \log\rho_0(w_0) + \sum_{k=1}^K h_{s_{k-1},s_k}(w_{k-1})$.
To justify taking expectations when $\KL(\nu_{s_0}\|P_{s_0}) < \infty$, note $T_s(Y_s) = \tr\cov(Z \mid Y_s) \le \E[\|Z\|^2 \mid Y_s]$, so conditional Jensen's inequality gives $\E_{P_s}[e^{T_s/4}] \le \E[e^{\|Z\|^2/4}] = 2^{D/2}$.
The entropy inequality (via truncation and monotone convergence) yields $\E_\nu T_s \le 4\KL(\nu\|P_s) + 2D\log 2$.
Combined with $h_{s,r} \le (b + b^2/2)T_s$ and $\int \rho(\log\rho)^-\,\dd P \le e^{-1}$, induction ensures every intermediate KL is finite and every increment is integrable, establishing the exact KL decomposition.
\end{proof}

\begin{proof}[Proof of Theorem~\ref{thm:stein}]
\emph{Part 1 (Exact population bound).}
Compact support bounds $D_\tau$ and its derivative at fixed $\tau > 0$.
Gaussian integration by parts in each coordinate of $\xi \sim \mathcal{N}(0, I_D)$ yields
\begin{equation*}
  \E_\xi\bigl[\xi^\top (D_\tau(y + \eta\xi) - z)\bigr] = \eta\,\E_\xi[\operatorname{div} D_\tau(Y)] = \frac{\eta}{\tau^2}\E_\xi V_\tau(Y).
\end{equation*}
Multiplying by $\tau^2/\eta$ and adding $\E_\xi\|D_\tau(Y) - z\|^2$ gives $\E_\xi \E_{\pi_\tau^Y}\|X - z\|^2 \ge d(z, M)^2$, since $\|x - z\|^2 \ge d(z, M)^2$ for every $x \in M$.
Dominated convergence as $\eta \downarrow 0$ at fixed $s > 0$ (using continuity of the Gaussian posterior moment and the uniform bound $\max_{x\in M}\|x - z\|^2$) yields $\lim_{\eta\downarrow 0} \mathcal{C}_{s,\eta}(y, z) = V_s(y) + \|D_s(y) - z\|^2$.

\emph{Part 2 (Pointwise estimation error).}
Fix $(y, z)$ with $M \cup \{z\} \subseteq B(0, H/2)$. Writing $G_g(\xi)$ for the integrand in~\eqref{eq:stein-cert} with $g$ replacing $D_\tau$, insert the empirical average formed with the exact $D_\tau$ between $\widehat{\mathcal{C}}_{s,\eta}(y, z)$ and $\mathcal{C}_{s,\eta}(y, z)$ to separate denoiser error from Monte Carlo error.
Set $\delta := \widetilde{D}_\tau(Y) - D_\tau(Y)$, so $\E_\xi\|\delta\|^2 = e_\eta(y)^2 < \infty$.
Since $M \cup \{z\} \subseteq B(0, H/2)$ implies $\|D_\tau(Y) - z\| \le H$,
\begin{equation*}
  \bigl|G_{\widetilde{D}_\tau}(\xi) - G_{D_\tau}(\xi)\bigr| \le \|\delta\|^2 + 2H\|\delta\| + \frac{\tau^2}{\eta}\|\xi\|\|\delta\|.
\end{equation*}
Taking expectation over $\xi$ with Cauchy--Schwarz and $\E\|\xi\|^2 = D$ bounds the denoiser-error contribution by $e_\eta(y)^2 + (2H + \tau^2\sqrt{D}/\eta)e_\eta(y)$ (identically for $-\xi$ and their average).
Conditionally on $(y, z)$, each exact antithetic pair $W = \frac{1}{2}(G_{D_\tau}(\xi) + G_{D_\tau}(-\xi))$ has mean $\mathcal{C}_{s,\eta}$ and satisfies
\begin{equation*}
  \operatorname{Var}(W \mid y, z) \le \E[W^2 \mid y, z] \le \E[G_{D_\tau}(\xi)^2 \mid y, z] \le 2H^4 + \frac{2\tau^4 D H^2}{\eta^2},
\end{equation*}
by convexity of the square and $(u + v)^2 \le 2u^2 + 2v^2$.
Averaging $K_{\mathrm{mc}}$ independent pairs divides the variance by $K_{\mathrm{mc}}$. Applying Jensen's inequality gives the sampling error term, completing Part~2.

\emph{Antithetic nonnegativity and Hutchinson limit.}
By the fundamental theorem of calculus and $\nabla D_\tau = \tau^{-2}\Sigma_\tau$ ($\Sigma_\tau(v) := \cov_{\pi_\tau^v}(X) \succeq 0$), each exact antithetic pair satisfies
\begin{equation*}
  W = \frac{\|D_\tau(y+\eta\xi)-z\|^2 + \|D_\tau(y-\eta\xi)-z\|^2}{2} + \frac{1}{2}\int_{-1}^1 \xi^\top \Sigma_\tau(y + t\eta\xi)\xi\,\dd t \ge 0.
\end{equation*}
Writing $G_\pm := G_{D_\tau}(\pm\xi)$, symmetry gives $\operatorname{Var}(W \mid y, z) = \operatorname{Var}(G_+ \mid y, z) - \frac{1}{4}\E[(G_+ - G_-)^2 \mid y, z] \le \operatorname{Var}(G_+ \mid y, z)$, while the zero-mean linear term $\frac{\tau^2}{\eta}\xi^\top(D_\tau(y) - z)$ cancels identically.
Under $M \cup \{z\} \subseteq B(0, H/2)$, $0 \le W \le H^2 + \frac{H^2}{4}\|\xi\|^2$, eliminating the $\eta^{-2}$ singularity.
At fixed $s > 0$ as $\eta \downarrow 0$, continuity and dominated convergence yield $W \to W_0 := \|D_s(y) - z\|^2 + \xi^\top \Sigma_s(y)\xi$ a.s.\ and in $L^2(\xi)$, with $\operatorname{Var}(W_0 \mid y, z) = 2\|\Sigma_s(y)\|_F^2 \le H^4/8$ (since $\xi^\top \Sigma_s \xi \stackrel{d}{=} \sum_i \lambda_i Z_i^2$ with $\operatorname{Var}(Z_i^2) = 2$).
\end{proof}

\begin{proof}[Proof of Corollary~\ref{cor:self-stein}]
\emph{(i)} Setting $s = 0$, $y = z$, and $\eta = \tau$ in Theorem~\ref{thm:stein} immediately yields~\eqref{eq:self-stein} and minimizes $\tau^2/\eta$ to $\tau$ over $\eta \in (0, \tau]$.
Since $\tau^2 = s^2 + \eta^2$, the ratio of squared multipliers relative to any $\eta \in (0, \tau)$ is $(\tau^2/\eta)^2 / \tau^2 = \tau^2/\eta^2 = 1 + (s/\eta)^2$.
\emph{(ii)} Setting $s = 0$, $y = z$, and $\eta = \tau$ in Theorem~\ref{thm:stein}(2) yields multiplier $\tau^2/\eta = \tau$ and local probe error $e_\tau(z)$ directly at any fixed $z \in \R^D$, requiring no support inclusion $z \in M$.
\emph{(iii)} On a flat $d$-dimensional affine subspace $M$ carrying the improper uniform measure $\mathcal{H}^d|_M$ and containing $z$, the Gaussian-normalized posterior gives the linear denoiser $D_\tau(z + \tau\xi) = z + \tau\xi_\parallel$ (writing $\xi = \xi_\parallel + \xi_\perp$), which directly satisfies Gaussian integration by parts and yields $\mathcal{C}_\tau(z) = \E[2\tau^2\|\xi_\parallel\|^2] = 2d\tau^2$ identically.

For a compact $C^3$ $d$-manifold $M$ with positive $C^1$ density $f$ (Theorem~\ref{thm:regimes}(1)), use the uniform tangent graph $x(u) = z + u + g(u)$ ($g(0) = Dg(0) = 0$, $D^2 g(0) = \mathrm{II}_z$) covering $M \cap B(z, \rho')$, and write $\omega(u) = f(x(u))\sqrt{\det(I + Dg(u)^\top Dg(u))}$.
Decompose $\xi = (\xi_\parallel, \xi_\perp) \in T_z M \times N_z M$, let $U \sim \mathcal{N}(0, I_d)$ be independent of $\xi$, and set $V = \xi_\parallel + U$. Shrink $\rho$ if needed and fix $0 < \delta < \min(\rho'/4, \rho/2)$ small enough that on $\{\tau\|\xi\| \le \delta\}$ and $\{\tau\|V\| < \rho\}$, the exponent $\psi = \tau^{-1}\langle \xi_\perp, g(\tau V)\rangle - \frac{1}{2}\tau^{-2}\|g(\tau V)\|^2$ obeys $|\psi| \le \|V\|^2/32$.
Uniformly over $z \in M$, both $\{\tau\|\xi\| > \delta\}$ and the posterior mass outside the patch contribute $O(e^{-c'/\tau^2})$, the former because $\Pr(\tau\|\xi\| > \delta) \le 2^{D/2}e^{-\delta^2/(4\tau^2)}$ and the latter by the exponent gap between $(\rho'-\delta)^2$ and $2\delta^2$.
On the retained event, setting $q = \|V\|^2$, $W = \mathbf{1}_{\{\tau\|V\|<\rho\}}(\omega(\tau V)/f(z))e^\psi$, $\mathcal{Z} = \E_U W$, and $\mathcal{M} = \E_U[W(q + \tau^{-2}\|g(\tau V)\|^2)]$, the rescaled posterior moment is $\mathcal{M}/\mathcal{Z}$.
Since $D^3 g(0)$ enters $\psi$ only at $O(\tau^2)$, expanding $W = 1 + \tau\mathcal{L} + R_\tau$ with $\mathcal{L} = \langle\nabla_M\log f(z), V\rangle + \frac{1}{2}\langle \xi_\perp, \mathrm{II}_z[V, V]\rangle$ gives $R_\tau = o_{L^4}(\tau)$ uniformly (and $O_{L^4}(\tau^2)$ if $f \in C^2$). Moreover, $\tau^{-2}\|g(\tau V)\|^2 = O(\tau^2\|V\|^4)$, and restricting to $\|U\| \le 1$ yields $\mathcal{Z}^{-1} \in L^2$ uniformly.
Thus $\mathcal{M}/\mathcal{Z} = m + \tau l + o_{L^1}(\tau)$ (or $O_{L^1}(\tau^2)$ if $f \in C^2$), where $m = \E_U q = d + \|\xi_\parallel\|^2$ and $l = \cov_U(q, \mathcal{L}) = 2\langle \xi_\parallel, \nabla_M\log f(z)\rangle + \langle \xi_\perp, \tr\mathrm{II}_z + 2\mathrm{II}_z[\xi_\parallel, \xi_\parallel]\rangle$.
The linear correction $l$ is odd under $(\xi_\parallel, \xi_\perp) \mapsto (-\xi_\parallel, -\xi_\perp)$, so $\E_\xi l = 0$ while $\E_\xi m = 2d$. Multiplying by $\tau^2$ gives $\mathcal{C}_\tau(z) = 2d\tau^2 + o(\tau^3)$ (or $+ O(\tau^4)$ if $f \in C^2$) uniformly over $z \in M$.
\end{proof}

\begin{proof}[Proof of Proposition~\ref{prop:stein-nec}]
Let $\Sigma_\tau(Y) := \cov_{\pi_\tau^Y}(X)$ with $Y = z + \tau\xi$.
If $\mu$ is centrally symmetric about $z$, then $D_\tau(z - \tau\xi) - z = -(D_\tau(z + \tau\xi) - z)$, so $\E_\xi D_\tau(Y) = z$.
Since $\nabla_\xi D_\tau(Y) = \tau^{-1}\Sigma_\tau(Y)$ and $\supp\mu \subseteq \overline B(z, c)$ implies $\lambda_{\max}(\Sigma_\tau) \le \tr\Sigma_\tau \le \E_{\pi_\tau^Y}\|X - z\|^2 \le c^2$, the coordinatewise Gaussian Poincar\'e inequality yields
\begin{equation*}
  \mathcal{D}_\tau(z) \le \E_\xi\|\nabla_\xi D_\tau(Y)\|_F^2 = \tau^{-2}\E_\xi\tr(\Sigma_\tau(Y)^2) \le \frac{c^2}{\tau^2}\E_\xi\tr\Sigma_\tau(Y) = \frac{c^2}{\tau^2}\mathcal{S}_\tau(z).
\end{equation*}
Substituting $\mathcal{S}_\tau = \mathcal{C}_\tau - \mathcal{D}_\tau$ gives $\mathcal{D}_\tau(z) \le \frac{c^2}{c^2+\tau^2}\mathcal{C}_\tau(z)$.

For $\mu = \frac{1}{2m}\sum_{j=1}^m(\delta_{ce_j} + \delta_{-ce_j})$ with $\alpha := c/\tau$, every support point satisfies $\|x\|^2 = c^2$, so $\mathcal{C}_\tau(0) = c^2$ identically.
Direct posterior normalization gives $D_\tau(\tau\xi) = c\bigl(\sum_{j=1}^m \sinh(\alpha\xi_j)e_j\bigr)\big/\bigl(\sum_{j=1}^m \cosh(\alpha\xi_j)\bigr)$.
Using $\cosh(\cdot) \ge 1$ and $\E[\sinh^2(\alpha\xi_j)] = \frac{1}{2}(\E[\cosh(2\alpha\xi_j)] - 1) = \frac{1}{2}(e^{2\alpha^2} - 1)$ yields $\mathcal{D}_\tau(0) \le \frac{c^2}{m^2}\sum_{j=1}^m \E[\sinh^2(\alpha\xi_j)] = \frac{c^2}{2m}(e^{2\alpha^2} - 1)$.
Combining with $\mathcal{D}_\tau(0) \le \frac{c^4}{c^2+\tau^2}$ completes the proof.
\end{proof}

\clearpage
\section{Experimental Details, Extended Results, and Additional Figures}
\label{app:exp}

\paragraph{Implementation and training details.}
All networks are trained with AdamW (weight decay $0.01$, cosine learning-rate decay, exponential moving average $0.995$) in PyTorch 2.6.0 on CUDA GPUs.
\begin{itemize}
\setlength{\topsep}{2pt}\setlength{\itemsep}{2pt}\setlength{\parsep}{0pt}
\item \textbf{OSM Roads ($D=2$).} Width $256$, $6{,}000$ steps, batch $1{,}024$, $32$ log-noise strata on $[s_{\min}, s_{\max}] = [0.025, 8.0]$, learning rate $0.002$, and 3 seeds per city for 12 models. Evaluation uses $N = 4{,}096$, 25-NFE PF-ODE Heun base sampling for post-hoc filters, local density by $0.85s_{\min}$ ball count, shared $0.83s_{\min}$ landmark-graph thinning across all methods, and threshold $3.5\,s_{\min}^2 = 1.75 \times 2d s_{\min}^2$, where full Self-Stein ($K_{\mathrm{mc}}=8$) runs at $63.0\,$ms P95 ($62.6\,$ms at $K_{\mathrm{mc}}=4$) versus $257.7\,$ms for VJP ($55.2\,$ms for 33-NFE Heun). Without the extra denoising step at the identical $3.5\,s_{\min}^2$ threshold ($K_{\mathrm{mc}}=8$, $28.4$ NFE, Table~\ref{tab:e2-real}), Self-Stein already reaches $0.012\%$ cavities, $0.102\%$ bridges, and $99.74\%$ short-street recall ($53.9\,$ms P50, $154.3\,$ms P95; at $K_{\mathrm{mc}}=4$ and $2.5\,s_{\min}^2$, $27.2$ NFE gives $0.013\%$ cavities at $67.6\,$ms P95 vs.\ $0.401\%$ and $257.7\,$ms for VJP).
\item \textbf{Allen 3D Neurons ($D=3$).} Identical architecture trained for $5{,}000$ steps on $[0.025, 4.0]$ across 12 \emph{Homo sapiens} and 12 \emph{Mus musculus} single-component SWC-format arbors. Evaluation uses $N = 4{,}096$, exact point-to-segment distance, and the same shared density-ordered thinning and transferred threshold $3.5\,s_{\min}^2$, running at $101.4\,$ms ($K_{\mathrm{mc}}=4$) and $127.1\,$ms ($K_{\mathrm{mc}}=8$) P95 versus $265.7\,$ms for VJP ($60.9\,$ms for 33-NFE Heun). Without the extra denoising step at the same $3.5\,s_{\min}^2$ threshold ($K_{\mathrm{mc}}=8$, $30.1$ NFE, Table~\ref{tab:e2-real}), Self-Stein achieves $0.030\%$ cavities, $0.024\%$ webbing, $0.098\%$ bridges, and $97.74\%$ tip recall at $98.5\,$ms P95 ($76.2\,$ms P50), confirming that cavity suppression comes directly from the Stein score while avoiding the inward endpoint contraction of a second Tweedie step ($K_{\mathrm{mc}}=4$ at $2.5\,s_{\min}^2$, $28.2$ NFE reaches $0.018\%$ cavities and $0.018\%$ webbing at $126.1\,$ms P95). With the extra step at $K_{\mathrm{mc}} = 8$, per-species webbing drops to $0.000\%$ (mouse) and $0.025\%$ (human).
\item \textbf{ABC CAD and Thingi10K ($d=2, D=3$).} Width $256$, $4{,}000$ steps, and batch $1{,}024$ on $[0.020, 4.0]$ across 24 watertight perforated parts per benchmark. Evaluation outputs fixed $N = 8{,}192$ points at $33$ NFE per part with exact point-to-triangle distance. Both VJP and Self-Stein share identical candidate oversampling ($N_{\mathrm{cand}} > N$, e.g.\ $9{,}768$ for $K_{\mathrm{mc}}=8$ and $10{,}080$ for FM + Self-Stein $K_{\mathrm{mc}}=4$), 8-nearest-neighbor density ranking, capped $0.83s_{\min}$ thinning, sparse-tail screening ($1{,}023$ or $1{,}032$ points, threshold $6\,s_{\min}^2 = 1.5 \times 2d s_{\min}^2$ for Self-Stein), and uniform trimming to $N$, while Extra denoising uses $32+1=33$ NFE. Full Self-Stein ($K_{\mathrm{mc}}=8$) runs at $90.4\,$ms P95 on ABC and $93.4\,$ms on Thingi10K versus $171.4\,$ms and $184.0\,$ms for VJP ($59.8\,$ms and $59.6\,$ms for 33-NFE Heun). On ABC CAD, full Self-Stein ($K_{\mathrm{mc}}=8$) cuts mean P99 point-to-surface distance from $1.65\,s_{\min}$ (PF-ODE Heun) to $1.23\,s_{\min}$.
\item \textbf{D3IL Avoiding ($D=64$).} 4-block feature-wise linear modulation (FiLM) velocity network of width $256$, $15{,}000$ steps, batch $256$, and learning rate $3\times 10^{-4}$ trained for 3 seeds on collision-free expert Cartesian rod trajectories (72 training and 24 test trajectories across 24 routes). Evaluation runs 512 decisions per seed with $K_{\mathrm{mc}} = 2$, $\tau = s_{\min} = 1/3$, and $t_\tau := 1/(1+\tau) = 3/4$; FM Heun (4/5-step) averages 4 Heun steps on $75\%$ of decisions and 5 Heun steps on $25\%$ ($8.5$ NFE, $8.90\,$ms P50). Likelihood proxy ranks candidates by mean squared velocity norm $\|v_{t_\tau}(t_\tau(z+\tau\xi))\|^2$. Divergence (FD) estimates $\operatorname{div} v_{t_\tau}(t_\tau z)$ via 2-pair central finite differences with Gaussian probes at scale $10^{-3}$ (forward-only, matched to Depth 5 and 64 NFE). Self-Stein ($K=8$) yields route entropy $4.38$ bits versus $2.62$ bits for Likelihood proxy, and mean demonstration distance $d_{\mathrm{demo}} = 0.70$ versus $1.33$ for Random ($K=8$).
\item \textbf{NFE accounting.} Reported NFE divides total denoiser queries (base sampling, extra denoising, and Stein probing) by the target sample count $N$: $\mathrm{NFE} = \frac{N_{\mathrm{cand}}}{N}(\mathrm{NFE}_{\mathrm{base}} + \mathrm{NFE}_{\mathrm{extra}}) + 2K_{\mathrm{mc}} f_{\mathrm{eval}}$, where $f_{\mathrm{eval}}$ is the ratio of probed points to $N$. On OSM and Allen ($N_{\mathrm{cand}} = N$, $\mathrm{NFE}_{\mathrm{base}} = 25$ for PF-ODE Heun or $33$ for FM Euler, $\mathrm{NFE}_{\mathrm{extra}} \in \{0,1\}$), shared $0.83s_{\min}$ thinning probes $f_{\mathrm{eval}} \approx 20\%\text{--}23\%$ after the optional extra denoising step and $f_{\mathrm{eval}} \approx 21\%\text{--}32\%$ without it ($28.4$ and $30.1$ NFE at $K_{\mathrm{mc}}=8$), discarding rejected points without resampling. On ABC and Thingi10K ($N_{\mathrm{cand}} > N$, $\mathrm{NFE}_{\mathrm{base}} = 25$, $\mathrm{NFE}_{\mathrm{extra}} \in \{0,1\}$), $f_{\mathrm{eval}} \approx 12.5\%$ yields exactly $33.0$ NFE.
\item \textbf{Domain evaluation metrics.} On curve networks (Table~\ref{tab:e2-real}, evaluated on retained $0.83s_{\min}$ landmarks at $s_{\min}=0.025$), \emph{Cav.\,\%} counts landmarks with support distance $d(z,M) > 2s_{\min}$; \emph{Bridge\,\%} counts undirected $4$-nearest-neighbor landmark edges whose midpoint satisfies $d(\tfrac{1}{2}(z_i+z_j), M) > 2s_{\min}$; \emph{Web.\,\%} counts Allen landmarks with $d(z,M) > 2s_{\min}$ within $6s_{\min}$ of a bifurcation node; and \emph{Short\,\%} and \emph{Tip\,\%} measure the exact arclength fraction within $1.5s_{\min}$ of a landmark (merging overlapping ball intervals) across OSM streets at or below each city's 25th length percentile and terminal Allen neurite branches, respectively. On watertight 3D solids (Table~\ref{tab:e3-solids}, $s_{\min}=0.020$, $N=8{,}192$ output points), \emph{Cavity\,\%} counts points with $d(z,M) > 2s_{\min}$; \emph{Intrusion\,\%} counts points with $d(z,M) > 2s_{\min}$ inside the mesh convex hull and outside the watertight solid interior; and \emph{Thin\,\%} is the percentage of reference samples on high-curvature and sharp-edge faces within $1.5s_{\min}$ of an output point.
\item \textbf{Controlled no-Stein ablation.} We compare full Self-Stein ($\widehat{\mathcal{C}}_\tau$) against the displacement-only score ($\widehat{\mathcal{D}}_\tau$) on the same $2K_{\mathrm{mc}} = 16$ denoiser queries ($K_{\mathrm{mc}} = 8$, $\tau = 0.05$, $2{,}000$ independent draws per class), separating on-manifold points on a non-uniform unit circle ($d = 1$) from center probes $z = 0$ inside $m$-axis symmetric cavities ($m \in \{1, 4, 8\}$; Table~\ref{tab:app-no-stein}).
\end{itemize}

\begin{table}[htbp]
\caption{Numerical verification of analytic predictions.}
\label{tab:app-e1}
\centering
\fontsize{8.5}{10.5}\selectfont
\setlength{\tabcolsep}{4.5pt}
\begin{tabular}{@{}>{\raggedright\arraybackslash}p{0.23\linewidth} >{\raggedright\arraybackslash}p{0.25\linewidth} >{\raggedright\arraybackslash}p{\dimexpr0.52\linewidth-4\tabcolsep\relax}@{}}
\toprule
Regime / Identity & Analytic Prediction & Numerical Result \\
\midrule
Two-point cavity ($g = 4, 6, 8, 10$) & $P_{2\text{-Euler}}/P_{\mathrm{exact}} \sim (\ell/\sinh\ell) e^{g^2/2}$ & $g{=}10$: exact $8.88{\times}10^{-24}$ vs.\ 2-step Euler $4.38\%$ ($4.93{\times}10^{21}$-fold, err $\le 7.11{\times}10^{-15}$) \\
\addlinespace[3.5pt]
Multi-step Euler (Prop.~\ref{prop:twopoint}) & $K$-step AM--GM bound, $I_M^{\mathrm{2E}}(\bar x) = 0$ & $40/40$ schedules obey bounds ($g{=}10$, uniform-$t$, $K{=}4$: $0.211\%$, $K{=}8$: $0.017\%$). Triangle ($s{=}0.05$): $-0.020$ vs.\ $-0.520$ \\
\addlinespace[3.5pt]
Multi-atom LDP ($a = 0.5$, 3-/4-atom) & $\Delta I_{M,a} = 0$ (interior), $>0$ (mixed) & 3-atom edge $0.839$ vs.\ $0.840$, circum.\ $1.041$ vs.\ $1.042$. 4-atom edge $0.559$ vs.\ $0.560$, circum.\ $0.864$ vs.\ $0.866$ (max inverse residual $\le 9.91{\times}10^{-14}$) \\
\addlinespace[3.5pt]
Curvature scaling (circle, sphere) & $d(D_s, M) = O(\kappa s^2)$ (slope $2$) & Circle $R{=}1.0$: $2.003$. Sphere $R{=}1.0$: $2.000$ \\
\addlinespace[3.5pt]
Y-junction webbing (3-ray cone) & $Q_s(x_* + sU) = \Theta(s)$ (slope $1$) & Log-log slope $1.00000$, limit $0.017005$ (err $< 10^{-16}$ for $s \le 0.05$) \\
\addlinespace[3.5pt]
Density-ratio identity \& multi-step KL & Thm.~\ref{thm:density}, 4-step KL, Cauchy prior & 4D max res.\ $5.17{\times}10^{-15}$, 4-step max res.\ $1.10{\times}10^{-14}$, paired KL gap $6.92{\times}10^{-16}$, Cauchy res.\ $4.82{\times}10^{-15}$, $0$ violations \\
\addlinespace[3.5pt]
Exact Stein identity (Thm.~\ref{thm:stein}(1)) & $\mathcal{C}_{s,\eta} = \E_{\xi,\pi_\tau^Y}\|X-z\|^2 \ge d(z,M)^2$ & 200 4D mixtures: max gap $1.24{\times}10^{-14}$, min margin $0.235$, $\eta/s{=}10^{-3}$ limit err $8.15{\times}10^{-6}$ \\
\addlinespace[3.5pt]
Curved-manifold Self-Stein & $\mathcal{C}_\tau(z) = 2d\tau^2 + O(\tau^4)$ (Cor.~\ref{cor:self-stein}(iii)) & Non-uniform $S^1$ finest slope $2.016$, $S^2$ finest slope $2.001$ (quad.\ diff $\le 1.92{\times}10^{-15}$) \\
\addlinespace[3.5pt]
$m$-axis cavity (Prop.~\ref{prop:stein-nec}) & $\mathcal{C}_\tau(0)/c^2 = 1$, $\mathcal{D}_\tau/c^2 \to 0$ & $24/24$ cases obey bounds. At $c/\tau{=}2, m{=}32$: $\mathcal{C}_\tau/c^2 = 1.000$ vs.\ $\mathcal{D}_\tau/c^2 = 0.159$ \\
\addlinespace[3.5pt]
Antithetic \& Hutchinson limit & Probe $W \ge 0$, $\operatorname{Var}(W) \to 2\|\Sigma_s\|_F^2$ ($\Sigma_s{=}\cov_{\pi_s^y}(X)$) & $204{,}800/204{,}800 \ge 0$ (unpaired: $40.3\%$ neg.). At $\eta/s{=}0.002$: var.\ $2.26054$ vs.\ $2.26052$, unpaired slope $-1.997$ \\
\bottomrule
\end{tabular}
\end{table}

\begin{table}[htbp]
\caption{Controlled same-budget ablation dropping the Stein term ($\widehat{\mathcal{D}}_\tau$ vs.\ $\widehat{\mathcal{C}}_\tau$ on $2K_{\mathrm{mc}}{=}16$ denoiser queries, $K_{\mathrm{mc}}{=}8$).}
\label{tab:app-no-stein}
\centering
\fontsize{8.5}{10.0}\selectfont
\setlength{\tabcolsep}{6.0pt}
\begin{tabular}{@{}l l c c@{}}
\toprule
Controlled Cavity Setting & Metric & Full Self-Stein ($\widehat{\mathcal{C}}_\tau$) & Without Stein ($\widehat{\mathcal{D}}_\tau$) \\
\midrule
Two-point cavity ($z{=}0$, exact) & Score $/ c^2$ at $c{=}0.5\tau\,/\,\tau\,/\,2\tau$ & \textbf{1.000\,/\,1.000\,/\,1.000} & 0.174\,/\,0.394\,/\,0.635 \\
Cavity $m{=}4$ ($c/\tau{=}2.0$) & Det.\,\% (at 95\% rec.)\,/\,AUROC & \textbf{54.65\,/\,0.941} & 12.25\,/\,0.873 \\
Cavity $m{=}8$ ($c/\tau{=}2.0$) & Det.\,\% (at 95\% rec.)\,/\,AUROC & \textbf{54.30\,/\,0.944} & 0.35\,/\,0.704 \\
Cavity $m{=}8$ ($c/\tau{=}1.5$) & Threshold-free AUROC & \textbf{0.642} & 0.132 \\
\bottomrule
\end{tabular}\par
\vspace{2pt}
{\raggedright\scriptsize In multi-directional cavities, opposing pulls cancel inside $D_\tau$, collapsing $\mathcal{D}_\tau$ relative to on-manifold fluctuations (Proposition~\ref{prop:stein-nec}), whereas Self-Stein remains anchored at $d(0, M)^2 = c^2$ independently of $m$.\par}
\end{table}

\begin{figure}[p]
  \centering
  \includegraphics[width=\textwidth]{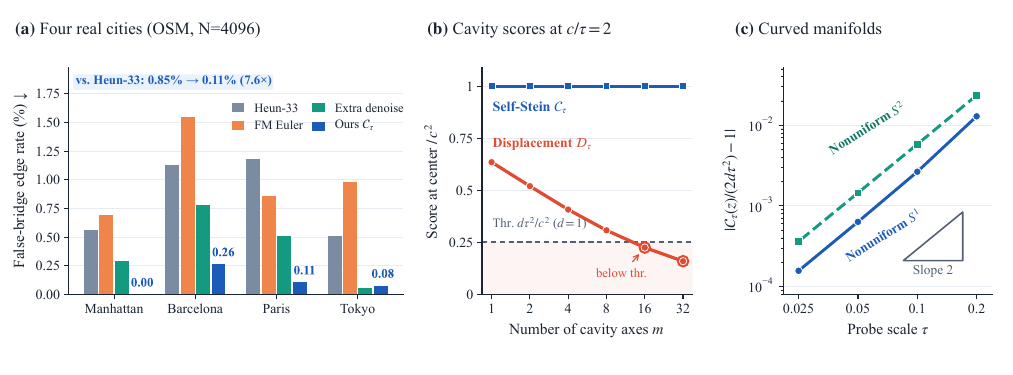}
  \caption{\textbf{Real OSM street networks and Self-Stein distance-bound scaling.} (a)~False-bridge rates across four city tiles comparing standard samplers, baselines, and Self-Stein filtering ($K_{\mathrm{mc}}{=}8$). (b)~Center score normalized by $c^2$ inside $m$-axis symmetric cavities at $c/\tau = 2$, where Self-Stein remains at $1.0$ while displacement-only $\mathcal{D}_\tau$ decays below its flat-manifold baseline $d\tau^2/c^2$ ($d{=}1$, Proposition~\ref{prop:stein-nec}). (c)~Relative deviation $|\mathcal{C}_\tau(z)/(2d\tau^2) - 1|$ on non-uniform $S^1$ and $S^2$, confirming fourth-order absolute remainder and cancellation of curvature and density gradients (Corollary~\ref{cor:self-stein}(iii)).}
  \label{fig:app-osm-cavity}
\end{figure}

\begin{figure}[p]
  \centering
  \includegraphics[width=\textwidth]{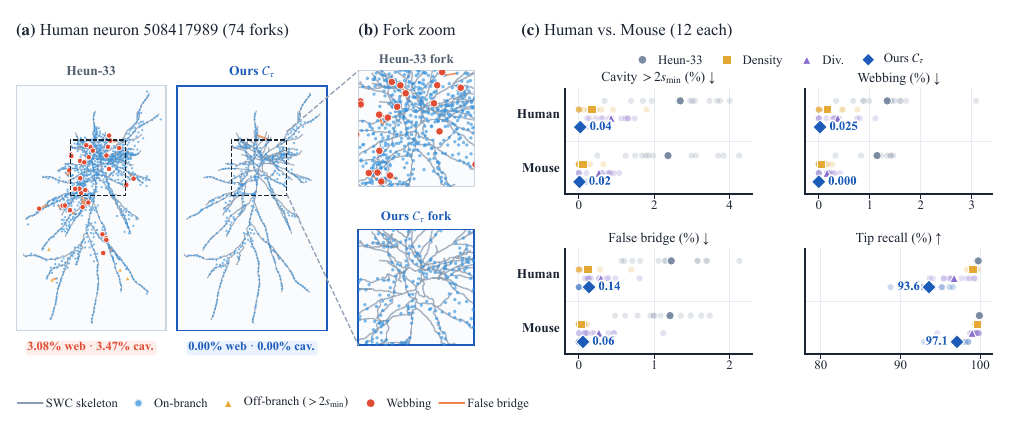}
  \caption{\textbf{Allen 3D neuronal arbors under the transferred 2D threshold.} (a)~Human cortical neuron reconstruction comparing 33-NFE PF-ODE Heun against Self-Stein filtering ($K_{\mathrm{mc}}{=}8$). (b)~Zoomed view of a bifurcation illustrating webbing suppression. (c)~Per-neuron distributions and species means across all 12 human and 12 mouse neurons.}
  \label{fig:app-allen}
\end{figure}

\clearpage
\begin{figure}[p]
  \centering
  \includegraphics[width=\textwidth]{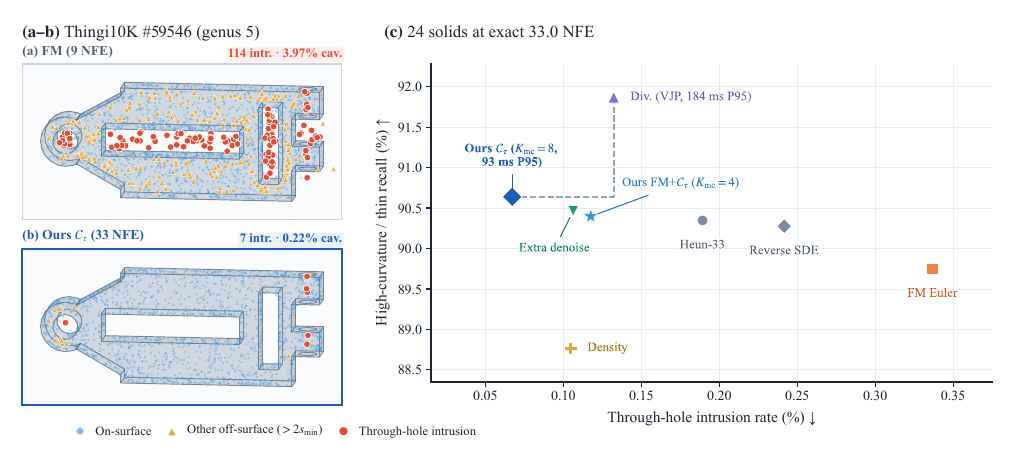}
  \caption{\textbf{Thingi10K watertight perforated 3D solids.} (a--b)~Qualitative comparison on Thingi10K \#59546 (genus 5) between 9-NFE FM Euler and 33-NFE Self-Stein ($K_{\mathrm{mc}}{=}8$). (c)~33-NFE frontier across 24 watertight meshes (genus 1--6).}
  \label{fig:app-thingi}
\end{figure}

\end{document}